\PassOptionsToPackage{hyperfootnotes=false}{hyperref}
\documentclass{article} % For LaTeX2e
\usepackage{iclr2027_conference,times}

\usepackage{amsmath,amsfonts,bm}

\def\eqref#1{equation~\ref{#1}}
\def\1{\bm{1}}

\DeclareMathAlphabet{\mathsfit}{\encodingdefault}{\sfdefault}{m}{sl}
\SetMathAlphabet{\mathsfit}{bold}{\encodingdefault}{\sfdefault}{bx}{n}

\usepackage{titletoc}
\usepackage{amsmath,amssymb}
\usepackage{booktabs}
\usepackage{caption}
\usepackage{pdflscape}
\usepackage{longtable}
\usepackage{placeins}
\usepackage{adjustbox}
\usepackage{subcaption}
\usepackage{graphicx}
\usepackage{hyperref}
\usepackage{multirow}
\usepackage{wrapfig}
\usepackage[table]{xcolor}
\usepackage{url}
\usepackage{xspace}
\usepackage{pifont}
\usepackage{enumitem}
\usepackage{fontawesome5}

\newcommand{\icon}{\raisebox{-2pt}{\includegraphics[width=1.34em]{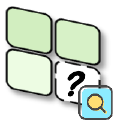}}\xspace}

\providecommand{\Description}[1]{}

\title{\icon ROAR: Random-Order Autoregressive Time Series Forecasting from a Visual Perspective}

\author{
    Jiong Cao\textsuperscript{1 *},
    Tian Huang\textsuperscript{1 *},
    \textbf{Gengyu Lyu}\textsuperscript{2 \(\dagger\)},
    Chunyi Hou\textsuperscript{3 \(\ddagger\)},
    Ziyu Zhou\textsuperscript{4},
    Zikun Di\textsuperscript{1}, \\
    \textbf{Ruiying Gao}\textsuperscript{5}
    \\[4pt]
    \textnormal{\textsuperscript{1}Beijing-Dublin International College, Beijing University of Technology}
    \\
    \textnormal{\textsuperscript{2}College of Cyberspace Science and Technology, Beijing University of Technology}
    \\
    \textnormal{\textsuperscript{3}East China Normal University}
    \\
    \textnormal{\textsuperscript{4}The Hong Kong University of Science and Technology} 
    \\
    \textnormal{\textsuperscript{5}School of Computer Science, University of Nottingham}
}

\iclrfinalcopy 
\begin{document}
\maketitle
\begingroup
\renewcommand{\thefootnote}{}
\footnotetext{%
    \textsuperscript{*}Equal contribution.
    \quad \textsuperscript{\(\dagger\)}Project lead.
    \quad \textsuperscript{\(\ddagger\)}Corresponding author: {houchunyi\_2026@stu.ecnu.edu.cn}.}
\endgroup

\begin{abstract}
Autoregressive (AR) models have been increasingly applied to time series forecasting, owing to their favorable scalability and ability to accommodate prediction tasks of different horizons.
% However, most existing AR time series models are constrained by inflexible AR modeling paradigms and overly rely on rigid teacher forcing.
However, most existing AR time series models are constrained by \emph{rigid AR modeling paradigms} and struggle with \emph{error accumulation}.
More general and flexible AR models and training methods for time series remain underexplored.
To bridge this gap, we introduce \textbf{ROAR}, a novel deep AR framework for time series forecasting.
\textbf{For AR modeling}, motivated by the additional spatial structure introduced by the visual representation of time series, we reformulate forecasting as a random-order AR generation task on the time series image. 
\textbf{For AR training}, we devise a dual-branch training pipline, which jointly supervises the entire backbone with signals from both teacher-forcing and free-running. 
These compact designs not only enable ROAR to learn richer contextual dependencies, but also narrow the training–inference mismatch, thereby alleviating the error accumulation incurred by the exposure bias. 
Comprehensive experiments conducted on 10 real-world benchmarks demonstrate that ROAR consistently achieves state-of-the-art performance while exhibiting superior robustness and generalization across multiple domains.
\faGithub\ \textbf{Our code is available at:} \url{https://github.com/buzhidaoqusm/ROAR}.
\end{abstract}

% {\centering
% \faGithub\ \textbf{Code:} \url{https://anonymous.4open.science/r/ROAR-6702}
% \par}

\section{Introduction}

Time series forecasting supports a wide range of applications, including weather~\citep{weatherforecasting}, transportation~\citep{trafficsurvey}, healthcare~\citep{ji2026fine}, finance~\citep{kronos}, energy~\citep{energysurvey}, and AIOps~\citep{aiops}.
Recently, deep forecasting models have improved accuracy by combining neural architectures with task-specific inductive biases~\citep{timemosaic,WaveTS,duet,graphpatchformer,KAFNet,SDformer}.
In parallel, the success of autoregressive (AR) modeling in language and vision has motivated decoder-only forecasters that predict future horizons sequentially~\citep{autoregressivesurvey,tsfmsurvey,timer,chronos}.
Their sequential formulation scales to different context and prediction lengths, making AR modeling a natural fit for general-purpose forecasting~\citep{MSAR}.

Most AR time series models nevertheless inherit a single chronological generation order from the underlying one-dimensional sequence.
This restricts training to a single token trajectory, whereas image AR models can exploit two-dimensional structure to organize generation in more varied ways \citep{VAR,hmar}.
AR forecasting also faces a train--inference mismatch: teacher forcing conditions on ground-truth prefixes during training, but inference conditions on the model's own predictions \citep{teacherforcing}.
Errors can therefore propagate through recursive roll-outs, especially when long horizons require many generation steps~\citep{exposurebias}.

Endogenous visual representations provide an avenue to revisit both issues.
By folding a periodic time series into a two-dimensional image, they preserve the temporal signal while introducing a spatial grid of visual tokens~\citep{visionts}.
However, existing vision-enhanced forecasters primarily use MAE-style reconstruction with a predefined prediction pattern~\citep{visionts,dmmv}, leaving open whether this spatial layout can support a more flexible AR factorization.
Unlike a temporal token sequence with a prescribed order, this grid admits multiple serialization orders while each token retains its physical position.
This property suggests an AR time series forecaster that learns from diverse generation trajectories rather than a rigid chronological one.

\begin{wrapfigure}{r}{0.52\textwidth}
    \begin{center}
    \vspace{-22pt}
    \includegraphics[width=1.0\linewidth]{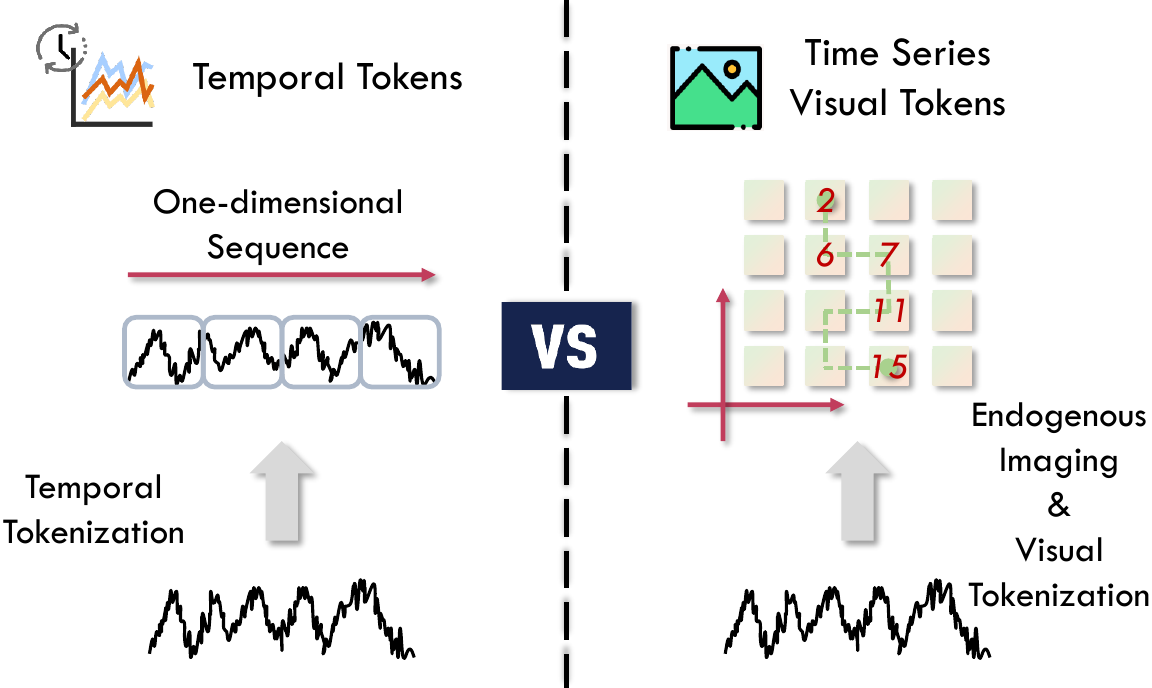}
    \end{center}
    \vspace{-4pt}
    \caption{\emph{Temporal Tokens} vs. \emph{Time Series Visual Tokens}.
    The two-dimensional layout of visual tokens supports random-order AR generation while preserving each token's physical position. \label{fig:1}}
    \vspace{-10pt}
\end{wrapfigure}

Based on the above reflections, we introduce \textbf{ROAR}, a \underline{\textbf{R}}andom-\underline{\textbf{O}}rder \underline{\textbf{A}}uto\underline{\textbf{R}}egressive framework for time series forecasting from a visual perspective.
As illustrated in Figure~\ref{fig:1}, ROAR renders a time series as an endogenous image and, during training, autoregressively predicts its future visual tokens under randomly sampled serialization orders.
The positional embedding remains tied to each token's physical location, so randomization changes the generation trajectory without discarding spatial identity.
The same target is consequently learned under multiple causal factorizations of the visual tokens.
The generated tokens are then restored to their physical order and decoded into the forecast.

On the other hand, to mitigate error accumulation during AR inference, we design a dual-branch training pipeline.
The dual-branch training pipeline includes a teacher-forcing branch and a free-running branch.
The teacher-forcing branch predicts tokens from ground-truth prefixes in parallel, while the free-running branch conditions recursively on the model's own outputs and mirrors inference.
Both branches supervise the same predictor in the series space; their joint optimization exposes it to inference-time inputs during training and reduces error propagation across AR steps.

Extensive experiments on 8 challenging real-world benchmarks demonstrate that ROAR achieves state-of-the-art forecasting performance, outperforming existing advanced forecasting baselines.

Our contributions are summarized as follows:
\begin{itemize}
    \item 
    We reformulate time series forecasting as a random-order AR generation task over endogenous visual tokens, using their two-dimensional layout to diversify generation trajectories and facilitate richer and more flexible context learning, thereby enhancing performance.
    
    \item 
    We propose a dual-branch training pipeline that combines teacher-forcing with free-running supervision for random-order AR training. 
    This design bridges the training-inference mismatch, mitigating exposure bias-induced error accumulation and improving robustness.
    
    \item 
    We comprehensively evaluate ROAR on 8 challenging real-world benchmarks across multiple domains, demonstrating state-of-the-art forecasting accuracy and strong stability, particularly for longer forecasting horizons requiring multiple AR rollouts.
\end{itemize}

\section{Background and Preliminaries}

\subsection{Autoregressive Time Series Forecasting}
\label{sec:ar_background}
Given historical observations $\mathcal{X}\in\mathbb{R}^{C\times O}$, time series forecasting predicts a future sequence $\mathcal{Y}\in\mathbb{R}^{C\times F}$, where $C$, $O$, and $F$ denote the numbers of channels, historical steps, and future steps, respectively.
ROAR follows the channel-independent setting \citep{patchtst,dlinear}; we therefore omit $C$ below and describe one channel at a time.
An AR model factorizes the joint distribution of a token sequence $\mathbf{X}=\{x_1,\ldots,x_L\}$ according to a chosen order:
\begin{equation}
    p(\mathbf{X})=\prod_{i=1}^{L}p(x_i\mid x_{<i}).
    \label{eq:standard_ar}
\end{equation}
DeepAR \citep{deepar} and SegRNN \citep{segrnn} established recurrent and segment-wise AR forecasting, while recent decoder-only models, including Timer \citep{timer,timerxl}, Chronos \citep{chronos}, TimesFM \citep{timesfm}, and Time-MoE \citep{timemoe}, scale next-token prediction to larger datasets and models.
Chronos is a pretrained time-series foundation model for zero-shot forecasting, whereas SCALER \citep{scaler} introduces efficient test-time scaling for LLM-based forecasting.
These methods serialize tokens in temporal order.
ROAR instead studies AR factorization over spatially organized visual tokens while retaining the physical position of every token.
Comparisons with Chronos and SCALER are reported in Appendix~\ref{app:lm_forecasters}.

\subsection{Vision-Enhanced Time Series Forecasting}
\label{sec:visual_background}
Vision-enhanced forecasters construct endogenous images from time series and apply visual representation learning to forecasting \citep{multimodal}.
VisionTS \citep{visionts} casts forecasting as image reconstruction with a pre-trained masked autoencoder \citep{mae}; DMMV \citep{dmmv} jointly models temporal signals and endogenous images; LDM4TS \citep{LDM4TS} uses multi-view visual representations; and TimeVLM \citep{timevlm} incorporates a vision-language backbone.
Following VisionTS, ROAR standardizes a single-channel history $x\in\mathbb{R}^{O}$, folds it by its dominant period $P$, and resizes the resulting matrix into a history image $I_h$.
A blank future region $I_f$ is appended on the right, yielding an endogenous image $I=[I_h,I_f]$ whose geometry is detailed in Appendix~\ref{app:token_geometry}.
Existing methods mainly recover the future region through masked reconstruction under a predefined prediction pattern.
ROAR uses the same type of endogenous representation but treats its two-dimensional layout as a set of positioned tokens over which multiple AR orders can be defined.
It is worth noting that the work most closely related 
to ours is RandAR~\citep{pang2025randar}, which applies random-order autoregression to natural-image generation.
Unlike RandAR, ROAR performs random-order AR modeling 
on endogenous visual tokens of time series and employs 
a dual-branch training objective that combines 
teacher-forcing with free-running.

\subsection{Problem Formulation: Random-Order Autoregression}
\label{sec:random_order_formulation}
Let $\mathbf{Z}_h=\{z_1^h,\ldots,z_N^h\}$ and $\mathbf{Z}_f=\{z_1^f,\ldots,z_M^f\}$ denote the visual tokens of the history and future regions.
For permutations $\pi_h$ and $\pi_f$ of their token indices, ROAR models the conditional distribution as
\begin{equation}
    p_\theta(\mathbf{Z}_f\mid\mathbf{Z}_h,\pi_h,\pi_f)
    =\prod_{i=1}^{M}p_\theta\!\left(z_{\pi_f(i)}^f\mid
    \mathbf{Z}_h^{\pi_h},\mathbf{Z}_{f,\pi_f(<i)}\right),
    \label{eq:randomized_ar}
\end{equation}
where $\mathbf{Z}_h^{\pi_h}$ is the permuted history sequence and $\mathbf{Z}_{f,\pi_f(<i)}$ contains the future tokens preceding step $i$ in the sampled order.
Each positional embedding remains attached to its token's physical location, so a permutation changes which token is predicted next without changing where that token belongs in the image.
Training over sampled permutations exposes the predictor to multiple causal factorizations of the same target. Choosing a deterministic future permutation recovers fixed-order autoregression, whereas sampling permutations train the predictor across multiple factorizations. 
Figure~\ref{fig:app_mae_roar} provides a visual comparison with MAE-style reconstruction~\cite{visionts}.

\section{Methodology}

% \subsection{Overview of ROAR}
% \label{sec:overview}

\begin{figure*}[!t]
    \centering
    \includegraphics[width=1.\linewidth]{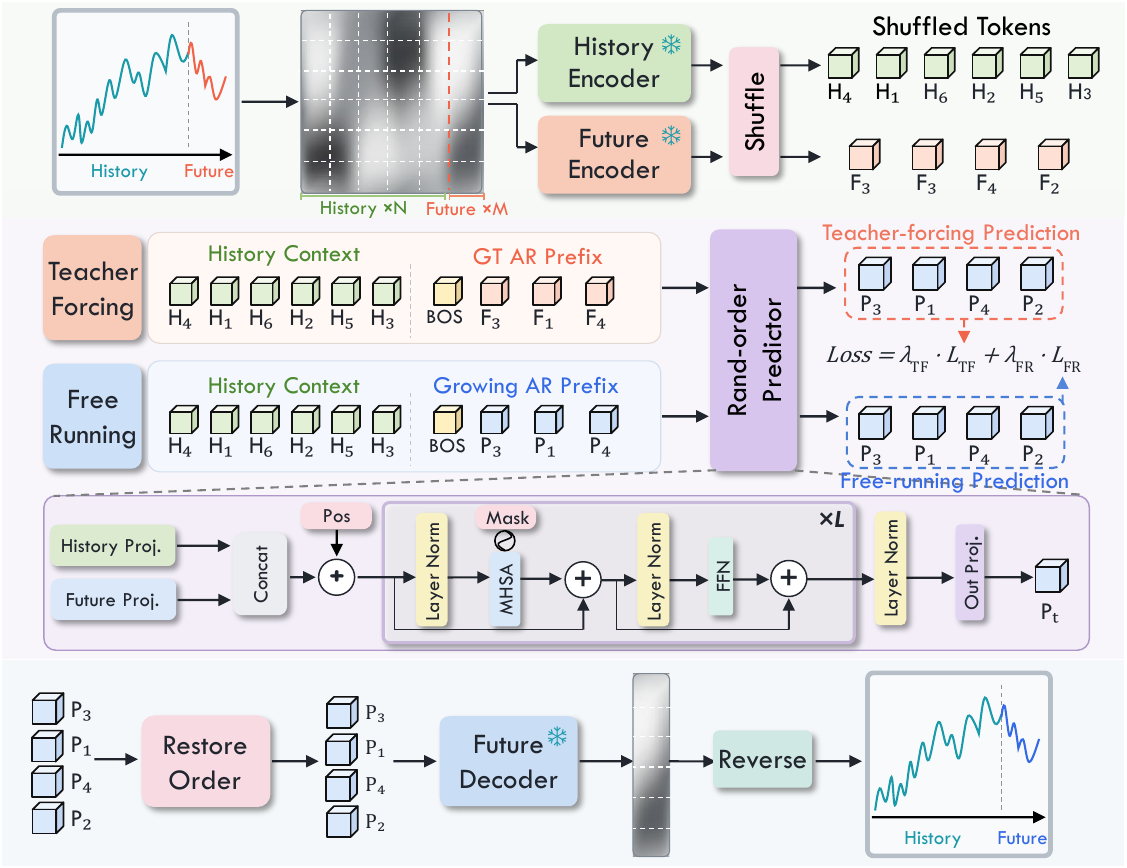}
    % \vspace{-12pt}
    \caption{\icon
    The overview of ROAR.
    The input series is rendered as an endogenous image, whose history and future regions are encoded into visual tokens by frozen encoders.
    Both token sets are permuted before entering the random-order token predictor, which is jointly optimized with teacher-forcing and free-running branches.
    The generated future tokens are restored to their physical positions, decoded into the future image region, and mapped back to the forecast sequence.}
    \label{fig:3}
\end{figure*}

Figure~\ref{fig:3} presents ROAR, which instantiates the random-order formulation in Equation~(\ref{eq:randomized_ar}) via four stages.
\ding{172} The input series is converted into an endogenous image whose left and right regions represent the observed history and the future to be predicted, respectively (Section~\ref{sec:visual_background}).
\ding{173} Frozen visual encoders map the history and future regions to historical prefix tokens and future target tokens during training (Section~\ref{sec:vra}).
\ding{174} The two token sets are permuted and serialized for a causal Transformer, which predicts future tokens in the sampled order and is optimized by the dual-branch objective (Sections~\ref{sec:ratg} and~\ref{sec:training}).
\ding{175} The generated tokens are restored to their physical positions, decoded into the future image region, and mapped back to the forecast sequence.
ROAR also applies reversible normalization \citep{reversible} before image construction and inverts it after decoding.

\subsection{Visual Tokenization}
\label{sec:vra}

Given the endogenous image $I=[I_h,I_f]$ introduced in Section~\ref{sec:visual_background}, ROAR tokenizes its history and future regions with two frozen visual encoders.
This produces the historical token set $\mathbf{Z}_h$ and future token set $\mathbf{Z}_f$ used by Equation~(\ref{eq:randomized_ar}).
The image construction, normalization, and exact token geometry are provided in Appendix~\ref{app:token_geometry}.

\noindent\textbf{Historical Visual Token Encoder.}
Following the visual tokenization used by VisionTS-style forecasters \citep{visionts}, the rendered image is partitioned into $h\times w$ patches and encoded into a grid of latent tokens.
A frozen history encoder $E_h(\cdot)$ maps the history region $I_h$ to $N$ historical visual tokens $\mathbf{Z}_h=\{z^h_1,z^h_2,\ldots,z^h_N\}$, which serve as the prefix context for AR generation.

\noindent\textbf{Future Visual Token Encoder.}
A frozen future encoder $E_f(\cdot)$ maps the future region $I_f$ to $M$ future visual tokens.
During training, the future region rendered from the ground-truth observations provides the targets $\mathbf{Z}_f=\{z^f_1,z^f_2,\ldots,z^f_M\}$.
The paired frozen decoder $D_f(\cdot)$ maps generated future tokens back to the pixel space.
After generation, ROAR restores the tokens to their physical order, decodes the future image region, joins it with the observed history region, and inverts the resizing and normalization to recover the forecast sequence.
Both visual encoders and the decoder are pre-trained by reconstruction and remain frozen during forecasting training.

\subsection{Random-Order Token Predictor}
\label{sec:ratg}

ROAR serializes the historical and future visual tokens for a random-order token predictor that implements Equation~(\ref{eq:randomized_ar}).

\noindent\textbf{Random Token Ordering.}
For each training sample, ROAR independently draws a history permutation $\pi_h$ and a future permutation $\pi_f$ and serializes the corresponding tokens in those orders.
Each positional embedding is bound to the token's physical location and is permuted together with that token.
The permutation therefore changes the serialization order---which token is predicted next---without removing the token's spatial identity.
A causal attention mask prevents each serialized position from attending to later positions in the sampled order.
At inference, ROAR uses a fixed history permutation and generates future blocks from left to right, making the forecast deterministic for a fixed checkpoint.

\noindent\textbf{Block-wise Causal Transformer.}
The serialized tokens are processed by a block-wise causal Transformer $G_\theta(\cdot)$.
Separate linear projections first map the historical and future tokens into a shared latent space, and a learnable $\mathrm{BOS}$ token marks the start of future-token generation.
The resulting sequence is passed through $L$ pre-norm layers \citep{attentionisallyourneed}, each containing masked multi-head self-attention and a feed-forward network.
Under the causal mask, the token at generation step $i$ is predicted from the entire serialized history and the earlier future tokens:
\begin{equation}
    \big(\mathbf{U}_h,\hat{z}^f_{\pi_f(i)}\big)
    =G_\theta\big(\mathbf{Z}_h^{\pi_h},\mathrm{BOS},
    \mathbf{Z}_{f,\pi_f(<i)}\big),
    \label{eq:one_step}
\end{equation}
where $\hat{z}^f_{\pi_f(i)}$ is obtained by applying the output projection to the final latent position.
At generation step $i$, $\pi_f(i)$ identifies the current future target, whose physical positional embedding remains fixed under permutation; the shifted-input construction is detailed in Appendices~\ref{app:randomized_training}-\ref{app:dual_branch}.
The Transformer also produces historical-position latents $\mathbf{U}_h$, but they are not passed through the output projection and receive no direct prediction loss.
Sampling a new pair $(\pi_h,\pi_f)$ for every training example optimizes Equation~\ref{eq:randomized_ar} over multiple generation orders rather than a single serialization.

% \begin{wrapfigure}{r}{0.52\textwidth}
%     \begin{center}
%     \vspace{-22pt}
%     \includegraphics[width=1.0\linewidth]{Figures/figure_1.pdf}
%     \end{center}
%     \vspace{-4pt}
%     \caption{\emph{Temporal Tokens} vs. \emph{Time Series Visual Tokens}.
%     The two-dimensional layout of visual tokens supports random-order AR generation while preserving each token's physical position. \label{fig:1}}
%     \vspace{-10pt}
% \end{wrapfigure}

% Both branches supervise the same random-order predictor and share the sampled permutations.
\subsection{Dual-Branch Training}
\label{sec:training}
\begin{wrapfigure}{r}{0.52\textwidth}
    \begin{center}
    \vspace{-18pt}
    \includegraphics[width=1.0\linewidth]{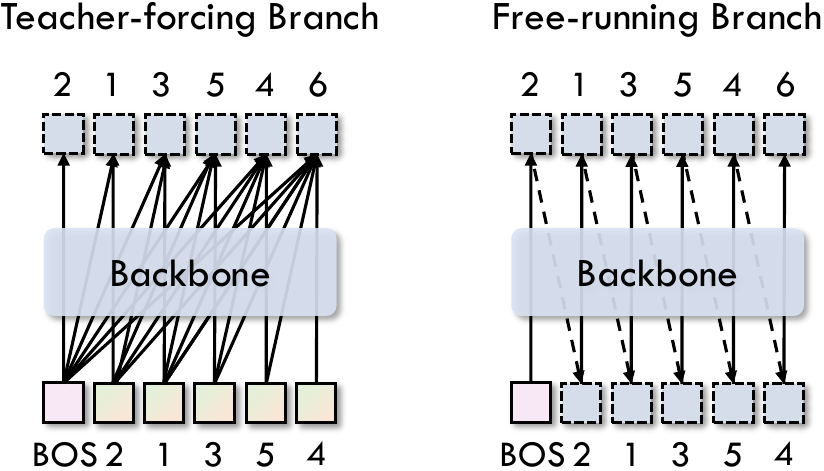}
    \end{center}
    \vspace{-2pt}
    \caption{Dual-branch training pipline.
    The teacher-forcing branch conditions on preceding ground-truth tokens, whereas the free-running branch conditions on tokens generated by the model.
    \label{fig:4}}
    \vspace{-22pt}
\end{wrapfigure}
Teacher forcing conditions each prediction on ground-truth prefix tokens and supports parallel AR training \citep{teacherforcing}.
During inference, the model instead conditions on its own preceding predictions; this difference is commonly described as exposure bias \citep{exposurebias}.
ROAR trains the same random-order token predictor with two branches that share the sampled permutations $(\pi_h,\pi_f)$, as shown in Figure~\ref{fig:4}.

\noindent\textbf{Teacher-Forcing Branch.}
The teacher-forcing branch supplies the ground-truth tokens as prefix context, allowing all $M$ predictions $\{\hat{z}^f_{\pi_f(i)}\}_{i=1}^{M}$ to be produced in one parallel forward pass~\citep{teacherforcing}.

\noindent\textbf{Free-Running Branch.}
The free-running branch starts from the $\mathrm{BOS}$ token and recursively generates the future tokens conditioned on its own preceding predictions, matching the autoregressive dependency used at inference.
Free-running operates within each 96-step training window; longer horizons are obtained at inference by recursively appending each decoded 96-step block to the history.

ROAR decodes the predictions of both branches into the series space through the inverse mapping in Section~\ref{sec:vra} and computes an L2 loss against the ground-truth future sequence $y\in\mathbb{R}^{F}$:
\begin{equation}
    \mathcal{L}=\lambda_{\mathrm{TF}}\big\|\hat{y}_{\mathrm{TF}}-y\big\|_2^2
    +\lambda_{\mathrm{FR}}\big\|\hat{y}_{\mathrm{FR}}-y\big\|_2^2,
    \label{eq:loss}
\end{equation}
where $\hat{y}_{\mathrm{TF}}$ and $\hat{y}_{\mathrm{FR}}$ are the decoded forecasts, and $\lambda_{\mathrm{TF}}$ and $\lambda_{\mathrm{FR}}$ balance the two objectives.
Because the visual encoders and decoder are frozen, both losses update only the block-wise causal Transformer, while supervision remains aligned with the final forecasting target.

\begin{table*}[h]
    \renewcommand{\arraystretch}{1.0}
    \setlength{\tabcolsep}{3.2pt}
    \centering
    \caption{The results of the full-shot experiments.
    The input context length is fixed at 672, and the prediction horizons are set to \{96, 192, 336, 720\}, respectively.
    A single model is trained for all prediction horizons.
    We report the average MSE and MAE of four prediction horizons.
    Best and second-best results are marked in \textbf{bold} and \underline{underlined}, respectively.
    \label{tab:2}
    }
    \resizebox{\textwidth}{!}{%
    \begin{tabular}{c|cc|cc|cc|cc|cc|cc|cc|cc|cc|cc}
    
    \toprule[1.5pt]
    
    \multicolumn{1}{c}{\multirow{2}{*}{\scalebox{0.7}{Models}}} & 
    \multicolumn{2}{c}{\scalebox{0.7}{\icon ROAR}} & 
    \multicolumn{2}{c}{\scalebox{0.7}{VisionTS}} & 
    \multicolumn{2}{c}{\scalebox{0.7}{TimeLLM}} & 
    \multicolumn{2}{c}{\scalebox{0.7}{TimeMixer}} & 
    \multicolumn{2}{c}{\scalebox{0.7}{TimeTK}} & 
    \multicolumn{2}{c}{\scalebox{0.7}{Timer-XL}} & 
    \multicolumn{2}{c}{\scalebox{0.7}{AutoHFormer}} & 
    \multicolumn{2}{c}{\scalebox{0.7}{iTransformer}} & 
    \multicolumn{2}{c}{\scalebox{0.7}{PatchTST}}  &
%      \multicolumn{2}{c}{\scalebox{0.7}{DLinear}}  &
    \multicolumn{2}{c}{\scalebox{0.7}{TimesNet}}  \\

    \multicolumn{1}{c}{} & 
    \multicolumn{2}{c}{\scalebox{0.8}{(\textbf{Ours})}} & 
    \multicolumn{2}{c}{\scalebox{0.8}{ \citeyearpar{visionts}}} & 
    \multicolumn{2}{c}{\scalebox{0.8}{ \citeyearpar{timellm}}} & 
    \multicolumn{2}{c}{\scalebox{0.8}{ \citeyearpar{timemixer}}} & 
    \multicolumn{2}{c}{\scalebox{0.8}{ \citeyearpar{timetk}}} & 
    \multicolumn{2}{c}{\scalebox{0.8}{\citeyearpar{timerxl}}} & 
    \multicolumn{2}{c}{\scalebox{0.8}{ \citeyearpar{autohformer}}} & 
    \multicolumn{2}{c}{\scalebox{0.8}{  \citeyearpar{itransformer}}} & 
    \multicolumn{2}{c}{\scalebox{0.8}{ \citeyearpar{patchtst}}} &
%      \multicolumn{2}{c}{\scalebox{0.8}{ \citeyearpar{dlinear}}} &
    \multicolumn{2}{c}{\scalebox{0.8}{ \citeyearpar{timesnet}}}  \\
    
    \midrule

    \multicolumn{1}{c}{\scalebox{0.7}{Metric}} & 
    \scalebox{0.7}{MSE} & \scalebox{0.7}{MAE} & 
    \scalebox{0.7}{MSE} & \scalebox{0.7}{MAE} & 
    \scalebox{0.7}{MSE} & \scalebox{0.7}{MAE} & 
    \scalebox{0.7}{MSE} & \scalebox{0.7}{MAE} & 
    \scalebox{0.7}{MSE} & \scalebox{0.7}{MAE} & 
    \scalebox{0.7}{MSE} & \scalebox{0.7}{MAE} & 
    \scalebox{0.7}{MSE} & \scalebox{0.7}{MAE} & 
    \scalebox{0.7}{MSE} & \scalebox{0.7}{MAE} & 
    \scalebox{0.7}{MSE} & \scalebox{0.7}{MAE} & 
%      \scalebox{0.7}{MSE} & \scalebox{0.7}{MAE} &
    \scalebox{0.7}{MSE} & \scalebox{0.7}{MAE}  \\

    \midrule
    
    {{\rotatebox[origin=c]{0}{\scalebox{0.75}{ETTm1}}}} &
    \textbf{\scalebox{0.75}{0.348}} & \underline{\scalebox{0.75}{0.385}} &
    
    \scalebox{0.75}{0.359} & \textbf{\scalebox{0.75}{0.378}} &
    
    \scalebox{0.75}{0.366} & \scalebox{0.75}{0.398} &
    
    \scalebox{0.75}{0.391} & \scalebox{0.75}{0.408} &

    \scalebox{0.75}{0.377} & \scalebox{0.75}{0.398} &

    \scalebox{0.75}{0.365} & \scalebox{0.75}{0.393} &

    \underline{\scalebox{0.75}{0.350}} & \scalebox{0.75}{0.386} &
     
    \scalebox{0.75}{0.384} & \scalebox{0.75}{0.409} &

    \scalebox{0.75}{0.358} & \scalebox{0.75}{0.393} &

%      \scalebox{0.75}{0.357} & \scalebox{0.75}{0.380} &

    \scalebox{0.75}{0.399} & \scalebox{0.75}{0.406}

     \\

     \midrule

     {{\rotatebox[origin=c]{0}{\scalebox{0.75}{ETTm2}}}} &
     \scalebox{0.75}{0.276} & \scalebox{0.75}{0.333} &

     \scalebox{0.75}{0.282} & \scalebox{0.75}{0.334} &

     \scalebox{0.75}{0.281} & \scalebox{0.75}{0.331} &

     \scalebox{0.75}{0.289} & \scalebox{0.75}{0.338} &

     \scalebox{0.75}{0.312} & \scalebox{0.75}{0.364} &

     \underline{\scalebox{0.75}{0.273}} & \textbf{\scalebox{0.75}{0.323}} &

     \textbf{\scalebox{0.75}{0.272}} & \underline{\scalebox{0.75}{0.329}} &

     \scalebox{0.75}{0.285} & \scalebox{0.75}{0.340} &

     \underline{\scalebox{0.75}{0.273}} & \scalebox{0.75}{0.331} &

%       \textbf{\scalebox{0.75}{0.267}} & \scalebox{0.75}{0.337} &

     \scalebox{0.75}{0.314} & \scalebox{0.75}{0.333} 
     
     \\

     \midrule

     {{\rotatebox[origin=c]{0}{\scalebox{0.75}{Exchange}}}} &

     \textbf{\scalebox{0.75}{0.328}} & \textbf{\scalebox{0.75}{0.392}} &

     \scalebox{0.75}{0.377} & \scalebox{0.75}{0.420} &

     \scalebox{0.75}{0.441} & \scalebox{0.75}{0.459} &

     \scalebox{0.75}{0.492} & \scalebox{0.75}{0.486} &

     \underline{\scalebox{0.75}{0.361}} & \underline{\scalebox{0.75}{0.410}} &

     \scalebox{0.75}{0.851} & \scalebox{0.75}{0.611} &

     \scalebox{0.75}{0.434} & \scalebox{0.75}{0.447} &

     \scalebox{0.75}{0.422} & \scalebox{0.75}{0.442} &

     \scalebox{0.75}{0.411} & \scalebox{0.75}{0.434} &

%       \scalebox{0.75}{0.549} & \scalebox{0.75}{0.502} &

     \scalebox{0.75}{0.993} & \scalebox{0.75}{0.659} 
     \\

     \midrule

     {{\rotatebox[origin=c]{0}{\scalebox{0.75}{Weather}}}} &
     \scalebox{0.75}{0.242} & \scalebox{0.75}{0.283} &

     \textbf{\scalebox{0.75}{0.220}} & \textbf{\scalebox{0.75}{0.254}} &

     \scalebox{0.75}{0.240} & \scalebox{0.75}{0.281} &

     \underline{\scalebox{0.75}{0.228}} & \underline{\scalebox{0.75}{0.268}} &

     \scalebox{0.75}{0.237} & \scalebox{0.75}{0.276} &

     \scalebox{0.75}{0.258} & \scalebox{0.75}{0.292} &

     \scalebox{0.75}{0.234} & \scalebox{0.75}{0.271} &

     \scalebox{0.75}{0.254} & \scalebox{0.75}{0.286} &

     \scalebox{0.75}{0.229} & \scalebox{0.75}{0.269} &

%       \scalebox{0.75}{0.237} & \scalebox{0.75}{0.285} &

     \scalebox{0.75}{0.264} & \scalebox{0.75}{0.293} 
     \\

     \midrule

     {{\rotatebox[origin=c]{0}{\scalebox{0.75}{Solar}}}} &
     \scalebox{0.75}{0.214} & \scalebox{0.75}{0.262} &

     \scalebox{0.75}{0.265} & \underline{\scalebox{0.75}{0.253}} &

     \scalebox{0.75}{0.238} & \scalebox{0.75}{0.307} &

     \scalebox{0.75}{0.210} & \scalebox{0.75}{0.265} &

     \scalebox{0.75}{0.227} & \scalebox{0.75}{0.259} &

     \scalebox{0.75}{0.236} & \textbf{\scalebox{0.75}{0.238}} &

     \textbf{\scalebox{0.75}{0.204}} & \scalebox{0.75}{0.266} &

     \scalebox{0.75}{0.215} & \scalebox{0.75}{0.279} &

     \underline{\scalebox{0.75}{0.209}} & \scalebox{0.75}{0.258} &

%       \scalebox{0.75}{0.222} & \scalebox{0.75}{0.282} &

     \scalebox{0.75}{0.213} & \scalebox{0.75}{0.295} 
     \\

     \midrule

     {{\rotatebox[origin=c]{0}{\scalebox{0.75}{Traffic}}}} &
     \scalebox{0.75}{0.421} & \scalebox{0.75}{0.291} &

     \scalebox{0.75}{0.406} & \underline{\scalebox{0.75}{0.261}} &

     \scalebox{0.75}{0.428} & \scalebox{0.75}{0.329} &

     \scalebox{0.75}{0.393} & \scalebox{0.75}{0.272} &

     \scalebox{0.75}{0.506} & \scalebox{0.75}{0.366} &

     \scalebox{0.75}{0.407} & \textbf{\scalebox{0.75}{0.254}} &

     \scalebox{0.75}{0.423} & \scalebox{0.75}{0.309} &

     \textbf{\scalebox{0.75}{0.388}} & \scalebox{0.75}{0.272} &

     \underline{\scalebox{0.75}{0.391}} & \scalebox{0.75}{0.275} &

%       \scalebox{0.75}{0.414} & \scalebox{0.75}{0.290} &

     \scalebox{0.75}{0.602} & \scalebox{0.75}{0.322} 
     \\

     \midrule

     {{\rotatebox[origin=c]{0}{\scalebox{0.75}{Environment}}}} &

     \textbf{\scalebox{0.75}{0.247}} & \textbf{\scalebox{0.75}{0.360}} &

     \scalebox{0.75}{0.271} & \scalebox{0.75}{0.388} &

     \scalebox{0.75}{0.268} & \scalebox{0.75}{0.372} &

     \underline{\scalebox{0.75}{0.254}} & \scalebox{0.75}{0.370} &

     \scalebox{0.75}{0.255} & \scalebox{0.75}{0.367} &

     \scalebox{0.75}{0.284} & \scalebox{0.75}{0.392} &

     \scalebox{0.75}{0.258} & \underline{\scalebox{0.75}{0.361}} &

     \scalebox{0.75}{0.305} & \scalebox{0.75}{0.414} &

     \scalebox{0.75}{0.268} & \scalebox{0.75}{0.384} &

%       \scalebox{0.75}{0.258} & \scalebox{0.75}{0.377} &

     \scalebox{0.75}{0.258} & \scalebox{0.75}{0.366} 
     \\

     \midrule

     {{\rotatebox[origin=c]{0}{\scalebox{0.75}{Wind}}}} &

     \textbf{\scalebox{0.75}{1.130}} & \textbf{\scalebox{0.75}{0.768}} &

     \scalebox{0.75}{1.151} & \underline{\scalebox{0.75}{0.770}} &

     \scalebox{0.75}{1.164} & \scalebox{0.75}{0.786} &

     \scalebox{0.75}{1.387} & \scalebox{0.75}{0.840} &

     \scalebox{0.75}{1.153} & \scalebox{0.75}{0.771} &

     \scalebox{0.75}{1.260} & \scalebox{0.75}{0.805} &

     \scalebox{0.75}{1.173} & \scalebox{0.75}{0.780} &

     \scalebox{0.75}{1.502} & \scalebox{0.75}{0.879} &

     \underline{\scalebox{0.75}{1.140}} & \scalebox{0.75}{0.775} &

%       \scalebox{0.75}{1.225} & \scalebox{0.75}{0.787} &

     \scalebox{0.75}{1.305} & \scalebox{0.75}{0.809} 
     \\

     % \midrule

     % {{\rotatebox[origin=c]{0}{\scalebox{0.75}{Solar}}}} &
     % \scalebox{0.75}{0.252} & \textbf{\scalebox{0.75}{0.244}} &

     % \scalebox{0.75}{0.270} & \scalebox{0.75}{0.306} &

     % \textbf{\scalebox{0.75}{0.226}} & \underline{\scalebox{0.75}{0.255}} &

     % \textbf{\scalebox{0.75}{0.226}} & \scalebox{0.75}{0.262} &

     % \underline{\scalebox{0.75}{0.233}} & \scalebox{0.75}{0.262} &    

     % \scalebox{0.75}{0.250} & \scalebox{0.75}{0.299} &

     % \scalebox{0.75}{0.641} & \scalebox{0.75}{0.639} &

     % \scalebox{0.75}{0.272} & \scalebox{0.75}{0.307} &

     % \scalebox{0.75}{0.369} & \scalebox{0.75}{0.355} &

     % \scalebox{0.75}{0.330} & \scalebox{0.75}{0.401} &

     % \scalebox{0.75}{0.301} & \scalebox{0.75}{0.319} 
     % \\

     \midrule

     \rowcolor{pink!40}\emph{\textbf{\scalebox{0.75}{Average}}} &

     \textbf{\scalebox{0.75}{0.401}} & \underline{\scalebox{0.75}{0.384}} &

     \scalebox{0.75}{0.416} & \textbf{\scalebox{0.75}{0.382}} &

     \scalebox{0.75}{0.428} & \scalebox{0.75}{0.408} &

     \scalebox{0.75}{0.456} & \scalebox{0.75}{0.406} &

     \scalebox{0.75}{0.428} & \scalebox{0.75}{0.401} &

     \scalebox{0.75}{0.492} & \scalebox{0.75}{0.413} &

     \scalebox{0.75}{0.418} & \scalebox{0.75}{0.394} &

     \scalebox{0.75}{0.469} & \scalebox{0.75}{0.415} &

     \underline{\scalebox{0.75}{0.410}} & \scalebox{0.75}{0.390} &

%       \scalebox{0.75}{0.410} & \scalebox{0.75}{0.389} &

     \scalebox{0.75}{0.543} & \scalebox{0.75}{0.435} 
     \\

    \bottomrule[1.5pt]
    \end{tabular}%
    }
\end{table*}

\section{Experiments}
In this section, we conduct extensive experiments to comprehensively evaluate the proposed ROAR framework.
Section~\ref{sec:4.1} describes the datasets used in this work.
Section~\ref{sec:4.2} describes the competing baselines.
Section~\ref{sec:4.3} details the experimental settings.
Section~\ref{sec:4.4} reports the main experimental results. 
Section~\ref{sec:4.5} presents comprehensive model analyses, including ablation studies, hyperparameter sensitivity analysis, robustness evaluation, and qualitative representation analysis.

\subsection{Datasets}\label{sec:4.1}

We evaluate ROAR on 10 real-world benchmark datasets.
These benchmarks are ETT (ETTh1, ETTh2, ETTm1 and ETTm2)~\citep{informer}, Weather~\citep{autoformer}, Exchange~\citep{lstnet}, Solar~\citep{lstnet,autoformer}, Traffic~\citep{autoformer}, Environment~\citep{timemmd}, and Wind~\citep{d3vae}.
% ETTh1 and ETTh2 are also used in the extended-horizon study and model analyses.
More information is provided in Appendix~\ref{app:datasets}.

\subsection{Baselines}\label{sec:4.2}
We select nine recent state-of-the-art deep forecasting models as baselines to provide a comprehensive evaluation.
These baselines include image-guided, text-guided, autoregressive, and purely numerical forecasting models, including VisionTS \citep{visionts}, Timer-XL \citep{timerxl}, AutoHFormer \citep{autohformer}, TimeLLM \citep{timellm}, TimeMixer \citep{timemixer}, TimeTK \citep{timetk}, iTransformer \citep{itransformer}, PatchTST \citep{patchtst}, and TimesNet \citep{timesnet}.
Detailed information about these baselines is provided in Appendix~\ref{app:baselines}.

\subsection{Setup}\label{sec:4.3}
Our experimental settings follow widely recognized works~\citep{timer,timerxl}.
We fix the input context length to 672 and set the future window to 96 \citep{timerxl,autotimes}.
For all benchmark datasets, we consider four prediction horizons: \{96, 192, 336, 720\}.
When the required forecasting horizon exceeds the future window, we perform autoregressive rolling generation during inference until the required prediction horizon is reached.
% Moreover, we adhere to the TFB protocol \citep{tfb} and do not use operations like \emph{Drop Last} to improve generation performance on the test sets.
More details are provided in Appendix~\ref{app:ImplementationDetails}.

\subsection{Main Results}\label{sec:4.4}

Table~\ref{tab:2} compares ROAR with 9 baselines on different benchmarks.
All methods share the same protocol of a 672-step input, a 96-step output window, and autoregressive rolling for longer horizons, so the table isolates the modeling choice rather than the inference procedure.
ROAR achieves the best average MSE (0.401) and the second-best average MAE (0.384), and ranks first on ETTm1 (MSE) and on Exchange, Environment, and Wind (MSE and MAE).
Two comparisons are informative.
\textbf{(1) Fixed versus random order over visual tokens.}
VisionTS renders the same endogenous image as ROAR but fills the future region by MAE-style reconstruction along a single predefined pattern.
ROAR attains lower MSE on six of the eight datasets and lowers the average MSE from 0.416 to 0.401.
The largest gains appear on Exchange (0.377 $\rightarrow$ 0.328), Solar (0.265 $\rightarrow$ 0.214), and Environment (0.271 $\rightarrow$ 0.247).
These series have weak or drifting periodicity, so a single predefined reconstruction pattern fits them poorly, and random-order generation over the future canvas helps most.
\textbf{(2) Visual tokens versus temporal tokens.}
The remaining baselines tokenize the raw series along the time axis and predict each 96-step block from those temporal tokens, whether the backbone is a Transformer (Timer-XL, AutoHFormer, PatchTST, iTransformer), an LLM (TimeLLM), or an MLP model (TimeMixer).
ROAR obtains a lower average MSE than every temporal-token baseline.
Against the two AR forecasters built for rolling generation, Timer-XL and AutoHFormer, ROAR lowers the average MSE by 18.5\% and 4.1\%, and it remains stable on Exchange, where Timer-XL degrades to 0.851.
This comparison supports our central claim that the two-dimensional layout of visual tokens and randomized generation trajectories capture contextual dependencies that a single chronological order over temporal tokens cannot.
An additional ablation on 1D temporal tokens further verifies the effectiveness of random-order autoregression (Appendix~\ref{app:control_1d}).
On Traffic, ROAR trails the best baseline by about 0.03 MSE; we discuss this gap in Appendix~\ref{app:limitations}.

\begin{figure}[h]
    \centering
    \includegraphics[width=\textwidth]{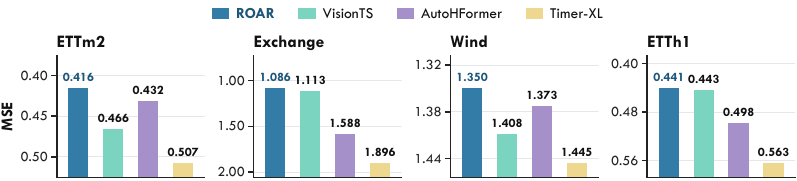}
    \vspace{-4pt}
    \caption{MSE at the extended horizon $H=1080$ on ETTm2, Exchange, Wind, and
    ETTh1, the four datasets on which ROAR alone has the lowest MSE at $H=1080$ (lower is
    better, and the y axis is inverted and zoomed, so read the printed values).
    Each bar is the mean over three seeds. The complete comparison is in
    Table~\ref{tab:ultra}.}
    \label{fig:ultra1080}
\end{figure}
\noindent\textbf{Ultra-Long-Horizon Forecasting.}
Since ROAR is designed to alleviate error accumulation in recursive generation, its advantage should grow with the number of inference steps.
Figure~\ref{fig:ultra1080} compares ROAR with VisionTS, Timer-XL, and AutoHFormer at $H=1080$ (12 recursive 96-step calls), and Table~\ref{tab:ultra} in Appendix~\ref{app:extended_horizons} extends the comparison to $H=2160$.
ROAR attains the best average MSE and MAE at all four extended horizons, and its margin over VisionTS grows from 3.6\% at the standard horizons to 5.5\%--6.8\%.
For example, on ETTm2 the MSE of Timer-XL rises from 0.507 at $H=1080$ to 0.643 at $H=2160$, whereas ROAR stays nearly flat (0.416 $\rightarrow$ 0.422).
The advantage is not universal. AutoHFormer is better on ETTm1 (all extended horizons) and Environment ($H\le1440$), Timer-XL on Solar ($H\ge1440$), and VisionTS on Weather ($H\le1440$) and, with Timer-XL, on ETTh2 ($H\le1800$).

\subsection{Model Analyses}\label{sec:4.5}
\subsubsection{Ablation Studies}
Table~\ref{tab:ablation_results} ablates the three components of ROAR on seven datasets.
Every variant keeps the tokenizer, predictor, optimizer, and rolling evaluation of the full model, and each cell averages four horizons over three seeds.
\textbf{Variant 1} removes random token ordering and always serializes tokens in raster order.
\textbf{Variant 2} removes the teacher-forcing objective and trains with the free-running branch alone.
\textbf{Variant 3} removes the free-running objective and trains with teacher forcing alone.
The full model is best on all seven datasets in both metrics, and the three variants fail in different ways.

\textbf{(i) Random ordering matters most where the temporal prior is weakest.}
Variant 1 degrades every dataset.
The loss is moderate on the ETT benchmarks (at most 3.0\%, on ETTh2) but large on Exchange, where MSE rises from 0.328 to 0.458 (+40\%).
Exchange has no stable periodicity, so a fixed raster trajectory carries little useful inductive bias, whereas training over random orders forces the predictor to model dependencies between arbitrary positions of the future canvas.
\textbf{(ii) Teacher forcing supplies the stable one-step signal.}
Variant 2 is never better than the full model, is the worst variant on ETTh1 (+8.2\%) and ETTh2 (+4.7\%), and also degrades Exchange (+23\%).
Without teacher forcing, the predictor learns from its own noisy predictions from the first epoch onward.
\textbf{(iii) The free-running branch drives recursive robustness.}
Variant 3 shows the largest degradations in the table, with MSE rising by 44\% on ETTm1, 32\% on ETTm2, and 18\% on Wind, and MAE inflated accordingly.
All horizons beyond $H=96$ are produced by recursive roll-outs, and a predictor trained only with teacher forcing has never consumed its own outputs, so exposure bias compounds across calls.
On Exchange, Variant~3 equals the full model because the selected configuration already sets the free-running weight to zero (Appendix~\ref{app:dual_branch}).
Together with (ii), this result shows that the best balance between the two branches is dataset dependent, which we examine next.
In summary, the three components are complementary. Teacher forcing anchors optimization, the free-running branch aligns training with inference, and random ordering enlarges the set of trajectories over which both objectives are optimized.
\begin{table*}[h]
    \small
    \caption{
    Ablation results.
    Variant 1 removes random token ordering and trains in raster order, Variant 2 removes the teacher-forcing objective and trains with the free-running branch alone, and Variant 3 removes the free-running objective and trains with teacher forcing alone.
    We report average results across different prediction horizons, and the best result is marked in \textbf{bold}.
    \label{tab:ablation_results}}
    \renewcommand{\arraystretch}{1.1}
    \setlength{\tabcolsep}{3pt}
    \centering

    \resizebox{\textwidth}{!}{%
    \begin{tabular}{c|cc|cc|cc|cc|cc|cc|cc}
    \toprule[1.5pt]

    Datasets &
    \multicolumn{2}{c|}{ETTh1} &
    \multicolumn{2}{c|}{ETTh2} &
    \multicolumn{2}{c|}{ETTm1} &
    \multicolumn{2}{c|}{ETTm2} &
%  \multicolumn{2}{c|}{Weather} &
    \multicolumn{2}{c|}{Exchange} &
    \multicolumn{2}{c|}{Environment} &
    \multicolumn{2}{c}{Wind}
    \\

    \midrule[0.5pt]

    Metrics &
    MSE & MAE &
    MSE & MAE &
    MSE & MAE &
    MSE & MAE &
%  MSE & MAE &
    MSE & MAE &
    MSE & MAE &
    MSE & MAE
    \\

    \midrule[0.5pt]

    \textbf{Variant 1} &
    0.398 & 0.430 &
    0.373 & 0.409 &
    0.351 & 0.388 &
    0.278 & 0.335 &
%  \textbf{0.241} & \textbf{0.282} &
    0.458 & 0.460 &
    0.253 & 0.365 &
    1.140 & 0.771
    \\

    \textbf{Variant 2} &
    0.424 & 0.450 &
    0.379 & 0.413 &
    0.357 & 0.393 &
    0.284 & 0.339 &
%  0.242 & 0.284 &
    0.402 & 0.432 &
    0.249 & 0.363 &
    1.131 & \textbf{0.768}
    \\

    \textbf{Variant 3} &
    0.402 & 0.434 &
    0.376 & 0.414 &
    0.502 & 0.466 &
    0.364 & 0.395 &
%  0.279 & 0.316 &
    \textbf{0.328} & \textbf{0.392} &
    0.250 & 0.368 &
    1.338 & 0.870
    \\

    \textbf{ROAR (full)} &
    \textbf{0.392} & \textbf{0.426} &
    \textbf{0.362} & \textbf{0.402} &
    \textbf{0.348} & \textbf{0.385} &
    \textbf{0.276} & \textbf{0.333} &
%  0.242 & 0.283 &
    \textbf{0.328} & \textbf{0.392} &
    \textbf{0.247} & \textbf{0.360} &
    \textbf{1.130} & \textbf{0.768}
    \\

    \bottomrule[1.5pt]

    \end{tabular}%
    }

\end{table*}

\subsubsection{Hyperparameter Sensitivity Analyses}

\begin{figure}[h]
    \centering
    \includegraphics[width=\textwidth]{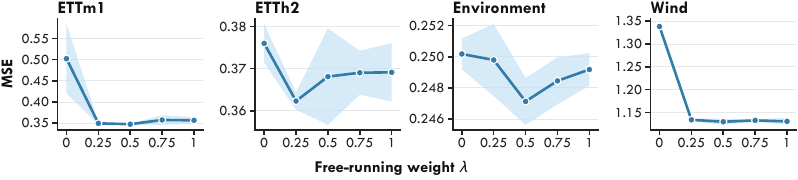}
    \vspace{-14pt}
    \caption{MSE versus the free-running weight $\lambda$ with all other
    settings fixed. Points are means over three seeds, and bands show $\pm1$
    standard deviation.}
    \label{fig:sensitivity}
\end{figure}
Having shown that the free-running branch matters, we now ask how sensitive ROAR is to its weight. We sweep the terminal free-running weight $\lambda$ over $\{0, 0.25, 0.5, 0.75, 1\}$ with three seeds per point and all other settings fixed. Figure~\ref{fig:sensitivity} shows two regimes. 
At $\lambda=0$ the free-running objective is absent, and MSE rises by 44.5\% on ETTm1 and 18.5\% on Wind, and by 3.9\% on ETTh2 and 1.2\% on Environment, matching Variant~3 in Table~\ref{tab:ablation_results}.
For any $\lambda\in[0.25,1]$, MSE stays within 2.9\% (ETTm1), 1.9\% (ETTh2), 1.1\% (Environment), and 0.4\% (Wind) of the best value, and the seed bands overlap.
The shallow minima at $\lambda=0.25$ on ETTh2 and $\lambda=0.5$ on Environment lie within one standard deviation of their neighbors and do not indicate a strong preference. What matters is exposing the predictor to its own generated context at all, not the exact mixing ratio, so $\lambda=0.5$ is a safe default.

\subsubsection{Robustness Analyses}
\begin{figure*}[h]
    \centering
    \includegraphics[width=1.\linewidth]{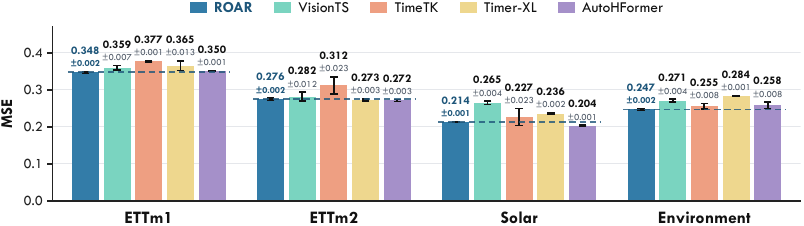}
    \caption{Robustness to random seeds in MSE\@.
    Each bar is the four-horizon average over three training seeds and the error bar is one sample standard deviation. The dashed line marks the mean of ROAR.
    ROAR is compared with the vision-based VisionTS, the numerical TimeTK, and the autoregressive Timer-XL and AutoHFormer on ETTm1, ETTm2, Solar, and Environment.
    The corresponding MAE figure is Figure~\ref{fig:app_robust_mae} in Appendix~\ref{app:seed_stability}.}
    \label{fig:robust}
\end{figure*}
Random ordering injects stochasticity into training, which raises the question of whether the trained forecaster is sensitive to the random seed.
Figure~\ref{fig:robust} reports the mean and standard deviation over three seeds for ROAR and four representative baselines on four datasets; the MAE counterpart is Figure~\ref{fig:app_robust_mae} in Appendix~\ref{app:seed_stability} and shows the same picture.
ROAR is among the most stable models in every panel.
Its MSE standard deviation is at most 0.002 on all four datasets: the smallest on ETTm2 and Solar, and within 0.001 of the smallest on ETTm1 and Environment, where AutoHFormer and Timer-XL are comparably stable.
By contrast, VisionTS varies by 0.007 on ETTm1 and 0.012 on ETTm2, and Timer-XL by 0.013 on ETTm1, and TimeTK by 0.023 on both ETTm2 and Solar.
On Solar, TimeTK reaches a competitive mean only with a seed spread more than twenty times larger than that of ROAR.
This stability does not come at the expense of accuracy, as ROAR has the lowest mean MSE on ETTm1 and Environment and trails the best mean by 0.004 on ETTm2 and 0.010 on Solar.
We attribute this behavior to random ordering itself.
Optimizing the expected loss over all serialization orders (Equation~\ref{eq:randomized_ar}) regularizes the predictor against fitting a single trajectory, and deterministic raster-order inference then reaches nearly the same solution across seeds.

\subsubsection{Representation Analysis}
\begin{figure}[!h]
    \centering
    \includegraphics[width=1.\textwidth]{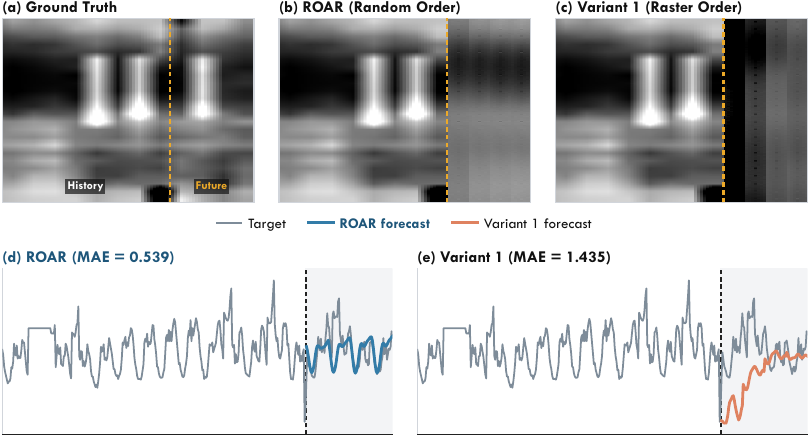}
    \caption{What the predictor draws with and without random ordering. ROAR and Variant~1 (identical except for raster-order training) generate the future region of the same ETTh1 test window (variable LUFL).
    (a) Ground-truth image, cropped to the last eight days of history and the four future blocks right of the dashed line.
    (b)--(c) Future regions generated by the two models from the same history.
    (d)--(e) Forecasts recovered from (b)--(c) by inverse rendering, with each title reporting the MAE for this window.}
    \label{fig:repr}
    \vspace{-10pt}
\end{figure}
The ablation shows that random ordering helps most where the temporal prior is weak; Figure~\ref{fig:repr} looks at what changes inside the model. 
We take ROAR and Variant~1 (raster-order training) from Table~\ref{tab:ablation_results}, feed both the same history image of an ETTh1 test window, and compare the four future blocks they generate.
ROAR continues the horizontal row structure of the history into the future region, and the decoded forecast follows the daily oscillation of the target.
Variant~1 generates an almost uniformly dark first block that breaks this structure; after inverse rendering, the break appears as a sharp drop at the start of the forecast, and the window MAE rises from 0.539 to 1.435.
This observation is consistent with the mechanism proposed in Section~\ref{sec:ratg}. A raster-order model is only ever trained to draw the first block from the history alone, so an error there propagates to every later block. 
The random-order model must instead draw each block so that it agrees with the history rows regardless of which blocks precede it, and therefore preserves the periodic structure.
The examples in Appendix~\ref{app:representation} show the same pattern on ETTh2, Wind, and Exchange, where Variant~1 draws a future region of the wrong brightness and forecasts a level far from the target, whereas ROAR follows the level shift at the end of the history.
These are individual windows rather than test-set averages; the aggregate effect is the Variant~1 row of Table~\ref{tab:ablation_results}.

\section{Conclusion and Future Work}
This paper presents ROAR, an autoregressive forecaster that generates the endogenous image of a time series in randomly sampled block orders, trained with a dual-branch training pipline that combines teacher-forcing and free-running.
On 10 benchmarks under a shared rolling protocol, one ROAR checkpoint per dataset is competitive with or superior to nine baselines at the standard horizons, ranks first in average error from $H=336$ onward, and reaches the best average error over the available datasets at every extended horizon up to 2160 steps.
Ablations confirm that random-order, teacher-forcing, and the free-running branch each contribute, and visualizations show that random ordering preserves the periodic structure that raster-order training breaks.
ROAR still trails the best baselines on the two benchmarks with the most channels and selects periodicity and predictor capacity per dataset.
Future work will explore cross-channel interactions within visual representations and data-driven mechanisms for determining periodicity and predictor capacity.
Furthermore, extending ROAR to a visually augmented joint-embedding architecture in latent space represents a promising research direction for mitigating the adverse effects of observational noise and developing more powerful autoregressive time series forecasters.

% In future work, we plan to model cross-channel interactions within the image representation and to infer periodicity and predictor capacity from the data rather than selecting them per dataset.
% Looking ahead, extending ROAR to a visually augmented joint embedding architecture in the latent space offers an interesting and promising research direction for mitigating the adverse effects of noise in the original observation space and developing more powerful autoregressive time series forecasters.

% We also intend to aggregate predictions over multiple generation orders at inference time and to extend the image geometry to irregularly sampled series.

\subsection*{AI Use Statement}
We used generative AI tools to edit the manuscript for readability, including correcting grammar, rephrasing sentences, and improving the flow of the text.
We did not use generative AI tools to generate data, develop the method or its claims, propose hypotheses, design the experiments, or analyze and interpret the results; theoretical proofs are not applicable to this work.
The authors reviewed every AI-edited passage and checked that its technical content and claims were unchanged.
We take responsibility for the final content of this work, including text edited with the aid of generative AI.

\subsection*{Ethics Statement}
This work studies methodology for time series forecasting and does not involve human subjects, personally identifiable information, or other sensitive data.
All experiments use publicly available benchmark datasets that are widely adopted in the forecasting literature, and we use them in accordance with their terms of release.
We do not foresee direct harmful applications of this work beyond those of time series forecasting in general.
All authors adhere to the ICLR Code of Ethics.

\subsection*{Reproducibility Statement}
All datasets used in this work are publicly available; their dimensionality, frequency, chronological splits, and folding periods are given in Appendix~\ref{app:datasets} and Table~\ref{tab:app_dataset_settings}.
The model architecture, image geometry, random-order predictor, and training objectives are described in Section~\ref{sec:4.3} and Appendix~\ref{app:implementation}, and the dataset-specific hyperparameters are listed in Appendix~\ref{app:benchmark_implementation}.
The rolling evaluation protocol shared by ROAR and all baselines is defined in Appendix~\ref{app:ImplementationDetails}, and the baseline implementations are described in Appendix~\ref{app:baselines}.
Seed identities and standard deviations are reported in Appendix~\ref{app:seed_stability}, the hyperparameter selection procedure is documented in Appendix~\ref{app:hyperparameter_search}, and a consolidated checklist is provided in Appendix~\ref{app:reproducibility}.
Source code is available at:~\url{https://github.com/buzhidaoqusm/ROAR}.

% \subsubsection*{Author Contributions}

\subsubsection*{Acknowledgments}
This work was supported by the National Key Research and Development Program of China (Grant No. 2025YFC3309600), the National Natural Science Foundation of China (Grant No. 62306020), the Inner Mongolia Autonomous Region Science and Technology Program (Grant No. 2025KJHZ0034), and the Beijing Natural Science Foundation (Grant No. L244009).

\bibliography{iclr2027_conference}

@article{teacherforcing,
  title     = {A learning algorithm for continually running fully recurrent neural networks},
  author    = {Williams, Ronald J and Zipser, David},
  journal   = {Neural Computation},
  pages     = {270--280},
  year      = {1989}
}

@inproceedings{KAFNet,
  title={Revitalizing canonical pre-alignment for irregular multivariate time series forecasting},
  author={Zhou, Ziyu and Huang, Yiming and Wang, Yanyun and Wu, Yuankai and Kwok, James and Liang, Yuxuan},
  booktitle={AAAI},
  pages={29115-29123},
  year={2026}
}

@article{ji2026fine,
  title={Fine-grained dynamic graph learning for irregular multivariate time series},
  author={Ji, Jinquan and Hou, Chunyi and Cao, Yu and Ma, Yukun and Yan, Jianzhuo},
  journal={Information Processing \& Management},
  volume={63},
  number={6},
  pages={104740},
  year={2026}
}

@inproceedings{WaveTS,
  title={Multi-order wavelet derivative transform for multivariate time series forecasting},
  author={Zhou, Ziyu and Hu, Jiaxi and Wen, Qingsong and Kwok, James and Liang, Yuxuan},
  booktitle={CIKM},
  pages={6701-6712},
  year={2026}
}

@inproceedings{SDformer,
  author    = {Zhou, Ziyu and Lyu, Gengyu and Huang, Yiming and Wang, Zihao and Jia, Ziyu and Yang, Zhen},
  title     = {SDformer: Transformer with Spectral Filter and Dynamic Attention for Multivariate Time Series Long‑term Forecasting},
  booktitle = {IJCAI},
  pages     = {5689--5697},
  year      = {2024}
}

@inproceedings{MSAR,
title={{MSAR}: Next-Scale Autoregressive Forecasting for Time Series via Modular Multi-Scale Decoupling},
author={Fanda Fan and Kuiye Ding and Liming Mao and Wang Bingsong and Yao Wang and Xiaorui Wang and Ruijie Jian and Zhipeng Liu and Luqi Gong and Zhenghua Lu and Chunjie Luo and Jianfeng Zhan},
booktitle={NeurIPS},
pages={1--26},
year={2026}
}

@article{exposurebias,
  title     = {Sequence level training with recurrent neural networks},
  author    = {Ranzato, Marc'Aurelio and Chopra, Sumit and Auli, Michael and Zaremba, Wojciech},
  journal   = {arXiv preprint arXiv:1511.06732},
  pages     = {1--16},
  year      = {2015}
}

@inproceedings{tsfmsurvey,
  title     = {Foundation models for time series analysis: A tutorial and survey},
  author    = {Liang, Yuxuan and Wen, Haomin and Nie, Yuqi and Jiang, Yushan and Jin, Ming and Song, Dongjin and Pan, Shirui and Wen, Qingsong},
  booktitle = {KDD},
  pages     = {6555--6565},
  year      = {2024}
}

@article{trafficsurvey,
  title     = {Spatio-temporal graph neural networks for predictive learning in urban computing: A survey},
  author    = {Jin, Guangyin and Liang, Yuxuan and Fang, Yuchen and Shao, Zezhi and Huang, Jincai and Zhang, Junbo and Zheng, Yu},
  journal   = {IEEE Transactions on Knowledge and Data Engineering},
  pages     = {5388--5408},
  year      = {2024}
}

@inproceedings{kronos,
  title     = {Kronos: A foundation model for the language of financial markets},
  author    = {Shi, Yu and Fu, Zongliang and Chen, Shuo and Zhao, Bohan and Xu, Wei and Zhang, Changshui and Li, Jian},
  booktitle = {AAAI},
  pages     = {25366--25373},
  year      = {2026}
}

@article{energysurvey,
  title     = {A hybrid machine learning and optimization framework for energy forecasting and management},
  author    = {Parvathareddy, Sravani and Yahya, Abid and Amuhaya, Lilian and Samikannu, Ravi and Suglo, Raymond Sogna},
  journal   = {Results in Engineering},
  pages     = {105425},
  year      = {2025}
}

@article{aiops,
  title     = {A survey of {AIOps} in the era of large language models},
  author    = {Zhang, Lingzhe and Jia, Tong and Jia, Mengxi and Wu, Yifan and Liu, Aiwei and Yang, Yong and Wu, Zhonghai and Hu, Xuming and Yu, Philip and Li, Ying},
  journal   = {ACM Computing Surveys},
  pages     = {1--35},
  year      = {2025}
}

@article{graphpatchformer,
  title     = {{Graph-Patchformer}: Patch interaction transformer with adaptive graph learning for multivariate time series forecasting},
  author    = {Hou, Chunyi and Yu, Yongchuan and Ji, Jinquan and Zhang, Siyao and Shen, Xumeng and Yan, Jianzhuo},
  journal   = {Neural Networks},
  pages     = {108140},
  year      = {2026}
}

@inproceedings{timemosaic,
  title     = {{TimeMosaic}: Temporal heterogeneity guided time series forecasting via adaptive granularity patch and segment-wise decoding},
  author    = {Ding, Kuiye and Fan, Fanda and Hou, Chunyi and Wang, Zheya and Wang, Lei and Yang, Zhengxin and Zhan, Jianfeng},
  booktitle = {AAAI},
  pages     = {20790--20798},
  year      = {2026}
}

@inproceedings{duet,
  title     = {{DUET}: Dual clustering enhanced multivariate time series forecasting},
  author    = {Qiu, Xiangfei and Wu, Xingjian and Lin, Yan and Guo, Chenjuan and Hu, Jilin and Yang, Bin},
  booktitle = {KDD},
  pages     = {1185--1196},
  year      = {2025}
}

@inproceedings{itransformer,
  title     = {{iTransformer}: Inverted transformers are effective for time series forecasting},
  author    = {Liu, Yong and Hu, Tengge and Zhang, Haoran and Wu, Haixu and Wang, Shiyu and Ma, Lintao and Long, Mingsheng},
  booktitle = {ICLR},
  pages     = {1--25},
  year      = {2024}
}

@inproceedings{autoformer,
  title     = {Autoformer: Decomposition transformers with auto-correlation for long-term series forecasting},
  author    = {Wu, Haixu and Xu, Jiehui and Wang, Jianmin and Long, Mingsheng},
  booktitle = {NeurIPS},
  pages     = {22419--22430},
  year      = {2021}
}

@inproceedings{informer,
  title     = {Informer: Beyond efficient transformer for long sequence time-series forecasting},
  author    = {Zhou, Haoyi and Zhang, Shanghang and Peng, Jieqi and Zhang, Shuai and Li, Jianxin and Xiong, Hui and Zhang, Wancai},
  booktitle = {AAAI},
  pages     = {11106--11115},
  year      = {2021}
}

@inproceedings{lstnet,
  title     = {Modeling long- and short-term temporal patterns with deep neural networks},
  author    = {Lai, Guokun and Chang, Wei-Cheng and Yang, Yiming and Liu, Hanxiao},
  booktitle = {SIGIR},
  pages     = {95--104},
  year      = {2018}
}

@inproceedings{timellm,
  title     = {{Time-LLM}: Time series forecasting by reprogramming large language models},
  author    = {Jin, Ming and Wang, Shiyu and Ma, Lintao and Chu, Zhixuan and Zhang, James and Shi, Xiaoming and Chen, Pin-Yu and Liang, Yuxuan and Li, Yuan-Fang and Pan, Shirui and others},
  booktitle = {ICLR},
  pages     = {1--24},
  year      = {2024}
}

@inproceedings{autotimes,
  title     = {{AutoTimes}: Autoregressive time series forecasters via large language models},
  author    = {Liu, Yong and Qin, Guo and Huang, Xiangdong and Wang, Jianmin and Long, Mingsheng},
  booktitle = {NeurIPS},
  pages     = {122154--122184},
  year      = {2024}
}

@inproceedings{visionts,
  title     = {{VisionTS}: Visual masked autoencoders are free-lunch zero-shot time series forecasters},
  author    = {Chen, Mouxiang and Shen, Lefei and Li, Zhuo and Wang, Xiaoyun Joy and Sun, Jianling and Liu, Chenghao},
  booktitle = {ICML},
  pages     = {8979--9007},
  year      = {2025}
}

@inproceedings{mae,
  title     = {Masked autoencoders are scalable vision learners},
  author    = {He, Kaiming and Chen, Xinlei and Xie, Saining and Li, Yanghao and Doll{\'a}r, Piotr and Girshick, Ross},
  booktitle = {CVPR},
  pages     = {16000--16009},
  year      = {2022}
}

@inproceedings{dmmv,
  title     = {Multi-modal view enhanced large vision models for long-term time series forecasting},
  author    = {Shen, ChengAo and Yu, Wenchao and Zhao, Ziming and Song, Dongjin and Cheng, Wei and Chen, Haifeng and Ni, Jingchao},
  booktitle = {NeurIPS},
  pages     = {103469--103496},
  year      = {2025}
}

@inproceedings{patchtst,
  title     = {A time series is worth 64 words: Long-term forecasting with transformers},
  author    = {Nie, Yuqi and Nguyen, Nam H and Sinthong, Phanwadee and Kalagnanam, Jayant},
  booktitle = {ICLR},
  pages     = {1--24},
  year      = {2023}
}

@inproceedings{timesnet,
  title     = {{TimesNet}: Temporal {2D-variation} modeling for general time series analysis},
  author    = {Wu, Haixu and Hu, Tengge and Liu, Yong and Zhou, Hang and Wang, Jianmin and Long, Mingsheng},
  booktitle = {ICLR},
  pages     = {1--23},
  year      = {2023}
}

@inproceedings{timetk,
  title     = {{Time-TK}: A multi-offset temporal interaction framework combining transformer and {Kolmogorov-Arnold} networks for time series forecasting},
  author    = {Zhang, Fan and Fan, Shiming and Wang, Hua},
  booktitle = {WWW},
  pages     = {7495--7506},
  year      = {2026}
}

@inproceedings{dlinear,
  title     = {Are transformers effective for time series forecasting?},
  author    = {Zeng, Ailing and Chen, Muxi and Zhang, Lei and Xu, Qiang},
  booktitle = {AAAI},
  pages     = {11121--11128},
  year      = {2023}
}

@article{autoregressivesurvey,
  title     = {Autoregressive models in vision: A survey},
  author    = {Xiong, Jing and Liu, Gongye and Huang, Lun and Wu, Chengyue and Wu, Taiqiang and Mu, Yao and Yao, Yuan and Shen, Hui and Wan, Zhongwei and Huang, Jinfa and others},
  journal   = {arXiv preprint arXiv:2411.05902},
  pages     = {1--54},
  year      = {2024}
}

@inproceedings{timerxl,
  title     = {{Timer-XL}: Long-context transformers for unified time series forecasting},
  author    = {Liu, Yong and Qin, Guo and Huang, Xiangdong and Wang, Jianmin and Long, Mingsheng},
  booktitle = {ICLR},
  pages     = {1--25},
  year      = {2025}
}

@inproceedings{multimodal,
  title     = {Multi-modal time series analysis: A tutorial and survey},
  author    = {Jiang, Yushan and Ning, Kanghui and Pan, Zijie and Shen, Xuyang and Ni, Jingchao and Yu, Wenchao and Schneider, Anderson and Chen, Haifeng and Nevmyvaka, Yuriy and Song, Dongjin},
  booktitle = {KDD},
  pages     = {6043--6053},
  year      = {2025}
}

@inproceedings{timevlm,
  title     = {{Time-VLM}: Exploring multimodal vision-language models for augmented time series forecasting},
  author    = {Zhong, Siru and Ruan, Weilin and Jin, Ming and Li, Huan and Wen, Qingsong and Liang, Yuxuan},
  booktitle = {ICML},
  pages     = {78478--78497},
  year      = {2025}
}

@inproceedings{VAR,
  title     = {Visual autoregressive modeling: Scalable image generation via next-scale prediction},
  author    = {Tian, Keyu and Jiang, Yi and Yuan, Zehuan and Peng, Bingyue and Wang, Liwei},
  booktitle = {NeurIPS},
  pages     = {84839--84865},
  year      = {2024}
}

@inproceedings{timer,
  title     = {Timer: Generative pre-trained transformers are large time series models},
  author    = {Liu, Yong and Zhang, Haoran and Li, Chenyu and Huang, Xiangdong and Wang, Jianmin and Long, Mingsheng},
  booktitle = {ICML},
  pages     = {32369--32399},
  year      = {2024}
}

@inproceedings{autohformer,
  title={Autohformer: Efficient hierarchical autoregressive transformer for time series prediction},
  author={Zhang, Qianru and Wen, Honggang and Li, Ming and Huang, Dong and Yiu, Siu-Ming and Jensen, Christian S and Li{\`o}, Pietro},
  booktitle={ICDE},
  pages={183--196},
  year={2026}
}

@inproceedings{timemmd,
  title     = {{Time-MMD}: Multi-domain multimodal dataset for time series analysis},
  author    = {Liu, Haoxin and Xu, Shangqing and Zhao, Zhiyuan and Kong, Lingkai and Kamarthi, Harshavardhan and Sasanur, Aditya B and Sharma, Megha and Cui, Jiaming and Wen, Qingsong and Zhang, Chao and Prakash, B Aditya},
  booktitle = {NeurIPS Datasets and Benchmarks Track},
  pages     = {77888--77933},
  year      = {2024}
}

@inproceedings{d3vae,
  title     = {Generative time series forecasting with diffusion, denoise, and disentanglement},
  author    = {Li, Yan and Lu, Xinjiang and Wang, Yaqing and Dou, Dejing},
  booktitle = {NeurIPS},
  pages     = {23009--23022},
  year      = {2022}
}

@article{chronos,
  title     = {Chronos: Learning the language of time series},
  author    = {Ansari, Abdul Fatir and Stella, Lorenzo and Turkmen, Caner and Zhang, Xiyuan and Mercado, Pedro and Shen, Huibin and Shchur, Oleksandr and Rangapuram, Syama Sundar and Arango, Sebastian Pineda and Kapoor, Shubham and others},
  journal   = {Transactions on Machine Learning Research},
  pages     = {1--42},
  year      = {2024}
}

@inproceedings{scaler,
  title     = {Efficient Test-Time Scaling for {LLM}-based Time Series Forecasting},
  author    = {Le, Xuan-May and Tran, Minh-Tuan and Luo, Ling and Aickelin, Uwe and Phung, Dinh and Le, Trung},
  booktitle = {KDD},
  pages     = {2437--2448},
  year      = {2026}
}

@inproceedings{timesfm,
  title     = {A decoder-only foundation model for time-series forecasting},
  author    = {Das, Abhimanyu and Kong, Weihao and Sen, Rajat and Zhou, Yichen},
  booktitle = {ICML},
  pages     = {10148--10167},
  year      = {2024}
}

@inproceedings{timemoe,
  title     = {{Time-MoE}: Billion-scale time series foundation models with mixture of experts},
  author    = {Shi, Xiaoming and Wang, Shiyu and Nie, Yuqi and Li, Dianqi and Ye, Zhou and Wen, Qingsong and Jin, Ming},
  booktitle = {ICLR},
  pages     = {1--33},
  year      = {2025}
}

@article{deepar,
  title     = {{DeepAR}: Probabilistic forecasting with autoregressive recurrent networks},
  author    = {Salinas, David and Flunkert, Valentin and Gasthaus, Jan and Januschowski, Tim},
  journal   = {International Journal of Forecasting},
  pages     = {1181--1191},
  year      = {2020}
}

@inproceedings{attentionisallyourneed,
  title     = {Attention is all you need},
  author    = {Vaswani, Ashish and Shazeer, Noam and Parmar, Niki and Uszkoreit, Jakob and Jones, Llion and Gomez, Aidan N. and Kaiser, Lukasz and Polosukhin, Illia},
  booktitle = {NeurIPS},
  pages     = {5998--6008},
  year      = {2017}
}

@inproceedings{reversible,
  title     = {Reversible instance normalization for accurate time-series forecasting against distribution shift},
  author    = {Kim, Taesung and Kim, Jinhee and Tae, Yunwon and Park, Cheonbok and Choi, Jang-Ho and Choo, Jaegul},
  booktitle = {ICLR},
  pages     = {1--25},
  year      = {2022}
}

@inproceedings{timemixer,
  title     = {{TimeMixer}: Decomposable multiscale mixing for time series forecasting},
  author    = {Wang, Shiyu and Wu, Haixu and Shi, Xiaoming and Hu, Tengge and Luo, Huakun and Ma, Lintao and Zhang, James and Zhou, Jun},
  booktitle = {ICLR},
  pages     = {1--27},
  year      = {2024}
}

@article{segrnn,
  title     = {{SegRNN}: Segment recurrent neural network for long-term time-series forecasting},
  author    = {Lin, Shengsheng and Lin, Weiwei and Wu, Wentai and Zhao, Feiyu and Mo, Ruichao and Zhang, Haotong},
  journal   = {IEEE Internet of Things Journal},
  pages     = {9861--9871},
  year      = {2026}
}

@article{weatherforecasting,
  title     = {Probabilistic weather forecasting with machine learning},
  author    = {Price, Ilan and Sanchez-Gonzalez, Alvaro and Alet, Ferran and Andersson, Tom R and El-Kadi, Andrew and Masters, Dominic and Ewalds, Timo and Stott, Jacklynn and Mohamed, Shakir and Battaglia, Peter and others},
  journal   = {Nature},
  pages     = {84--90},
  year      = {2025}
}

@article{LDM4TS,
  title     = {Vision-enhanced time series forecasting via latent diffusion models},
  author    = {Ruan, Weilin and Zhong, Siru and Wen, Haomin and Liang, Yuxuan},
  journal   = {arXiv preprint arXiv:2502.14887},
  pages     = {1--25},
  year      = {2025}
}

@inproceedings{hmar,
  title     = {{HMAR}: Efficient hierarchical masked auto-regressive image generation},
  author    = {Kumbong, Hermann and Liu, Xian and Lin, Tsung-Yi and Liu, Ming-Yu and Liu, Xihui and Liu, Ziwei and Fu, Daniel Y and R{\'e}, Christopher and Romero, David W},
  booktitle = {CVPR},
  pages     = {2535--2544},
  year      = {2025}
}

@inproceedings{pang2025randar,
  title        = {{RandAR}: Decoder-only autoregressive visual generation in random orders},
  author       = {Pang, Ziqi and Zhang, Tianyuan and Luan, Fujun and Man, Yunze and Tan, Hao and Zhang, Kai and Freeman, William T. and Wang, Yu-Xiong},
  booktitle    = {CVPR},
  pages        = {45--55},
  year         = {2025}
}
\bibliographystyle{iclr2027_conference}

\clearpage

\appendix

\onecolumn
\clearpage
\addtocontents{toc}{\protect\setcounter{tocdepth}{2}}
\appendix

% \begin{center}
%     \Large{\Huge Appendix (Supplementary Material)}\\
% \end{center}
% \vskip 4mm
% \startcontents[sections]\vbox{\sc\Large Table of Contents}
% \vspace{2mm}
% \hrule height .8pt
% \vspace{-2mm}
% \printcontents[sections]{l}{1}{\setcounter{tocdepth}{2}}
% \vspace{2mm}
% \hrule height .8pt
% \vskip 10mm

% \clearpage

\section{Experimental Details}
\label{app:experimental_details}

\subsection{Benchmarks and Data Processing}
\label{app:datasets}

The 10 benchmarks in Table~\ref{tab:2} are ETTm1 and ETTm2~\citep{informer},
Exchange and Solar~\citep{lstnet}, Weather and Traffic~\citep{autoformer},
Environment~\citep{timemmd}, and
Wind~\citep{d3vae}. We also document supplementary ETTh1 and ETTh2 runs.
Table~\ref{tab:app_dataset_settings} records the dimensions,
chronological splits, native sampling intervals, and folding periodicities
used by the completed runs.

\begin{table*}[!ht]
  \caption{Dataset and rendering settings used by the reported ROAR runs. All
  datasets use a 672-step history, a 96-step training target, and chronological
  splits. Periodicity is the row length used by the sequence-to-image folding
  operator.}
  \label{tab:app_dataset_settings}
  \centering
  \small
  \setlength{\tabcolsep}{7pt}
  \begin{tabular}{ccccccc}
    \toprule
    Dataset & Dim. & History & Split & Frequency & Periodicity & Domain \\
    \midrule
    ETTm1             &   7 & 672 & 6:2:2 & 15 minutes & 96 & Electricity \\
    ETTm2             &   7 & 672 & 6:2:2 & 15 minutes & 96 & Electricity \\
    ETTh1             &   7 & 672 & 6:2:2 & 1 hour     & 24 & Electricity \\
    ETTh2             &   7 & 672 & 6:2:2 & 1 hour     & 24 & Electricity \\
    Exchange          &   8 & 672 & 7:1:2 & 1 day      & 24 & Economy \\
    Weather           &  21 & 672 & 7:1:2 & 10 minutes & 144 & Environment \\
    Solar             & 137 & 672 & 7:1:2 & 10 minutes & 144 & Energy \\
    Traffic           & 862 & 672 & 7:1:2 & 1 hour     & 24 & Transportation \\
    Environment       &   1 & 672 & 7:1:2 & 1 day      & 7   & Environment \\
    Wind              &   7 & 672 & 7:1:2 & 15 minutes & 96  & Energy \\
    \bottomrule
  \end{tabular}
\end{table*}

\paragraph{Chronological splits and standardization.}
ETTm1, ETTm2, ETTh1, and ETTh2 use the established 12/4/4-month split implemented by the ETT
loader, equivalent to 60/20/20. The remaining datasets use the custom-data
loader and a 70/10/20 split; the executed Solar runs also use this split.
For every dataset, a separate standard scaler is fitted to each numerical
variable using the training interval only and then reused unchanged for
validation and test data. The date column is retained for chronological
indexing and time-marker construction but is not a forecast target. The
current ROAR forward path consumes only the numerical history; it does not use
calendar markers.

\paragraph{Window construction without target leakage.}
Let the target interval of a split be $[b_s,e_s)$, the context length be
$L=672$, and the requested horizon be $H$. A valid origin $t$ has an input
$X_{t-L:t}$ and a target $Y_{t:t+H}$ with the complete target contained in
$[b_s,e_s)$. Validation and test inputs may therefore include up to $L$
observations immediately before the split boundary, as is standard for
forecasting, while their target timestamps remain inside the requested split.
Training windows and all fitted preprocessing statistics are restricted to
the training interval.

\paragraph{Channel handling.}
All experiments use the multivariate forecasting objective, but the ROAR core
is channel independent. The ETT loader returns a multivariate window and the
model reshapes its $C$ variables into $C$ image instances. The custom-data
loader expands its index by the number of channels and returns one variable
per item. In both cases, the same visual tokenizer and predictor parameters
are shared across variables, and errors are pooled over all variables,
origins, and forecast steps. Consequently, ROAR benefits from shared
cross-series training but does not explicitly model contemporaneous
cross-variable interactions.

\subsection{Baselines}
\label{app:baselines}

The main table compares ROAR with the image-based VisionTS~\citep{visionts};
the language-guided TimeLLM~\citep{timellm}; the autoregressive
Timer-XL~\citep{timerxl} and AutoHFormer~\citep{autohformer}; and the numerical
or patch-based methods TimeMixer~\citep{timemixer}, TimeTK~\citep{timetk},
iTransformer~\citep{itransformer},
PatchTST~\citep{patchtst}, and
TimesNet~\citep{timesnet}. As specified in the main text, all methods use a
672-step input, a 96-step output window, and recursive rolling for longer
horizons.

\subsection{Implementation Details and Forecasting Protocol}
\label{app:ImplementationDetails}

Each run trains a model with a 672-step history and a 96-step target.
The interface also carries a 48-step label segment, but the ROAR wrapper passes
only the historical values and the final 96 target values to the visual
forecasting core. A single checkpoint is evaluated at
$H\in\{96,192,336,720\}$; no horizon-specific model is fitted.

For $H>96$, the model is called recursively. At rollout step $r$, the next
96-step block is generated without a future target, appended to the current
history, and the most recent $L$ observed-or-generated values become the next
input. The numbers of model calls for $H=96,192,336,$ and $720$ are therefore
1, 2, 4, and 8. When $H$ is not divisible by 96, the final generated block is
truncated to the required length. Ground-truth future observations are never
fed back.

Each horizon is evaluated on its complete set of valid chronological test
windows. The test loader uses \texttt{shuffle=False} and
\texttt{drop\_last=False}. Predictions from all batches are concatenated
before computing metrics, so a smaller final batch contributes in proportion
to its number of targets. With $N_H$ scalar targets after pooling origins, steps, and variables,
we report
\begin{equation}
  \operatorname{MSE}_H=\frac{1}{N_H}\sum_{i=1}^{N_H}(y_i-\hat y_i)^2,
  \qquad
  \operatorname{MAE}_H=\frac{1}{N_H}\sum_{i=1}^{N_H}|y_i-\hat y_i|.
  \label{eq:app_forecast_metrics}
\end{equation}
Evaluation uses \texttt{inverse=False}; hence the reported errors are
on the training-standardized scale, matching the main table. The Average
column is the unweighted arithmetic mean of the four horizon metrics.

\section{Implementation of the Visual Autoregressive Model}
\label{app:implementation}

\subsection{Conceptual Comparison with MAE-Style Forecasting}
\label{app:conceptual_comparison}

\begin{figure}[h]
    \centering
    \includegraphics[width=0.83\linewidth]{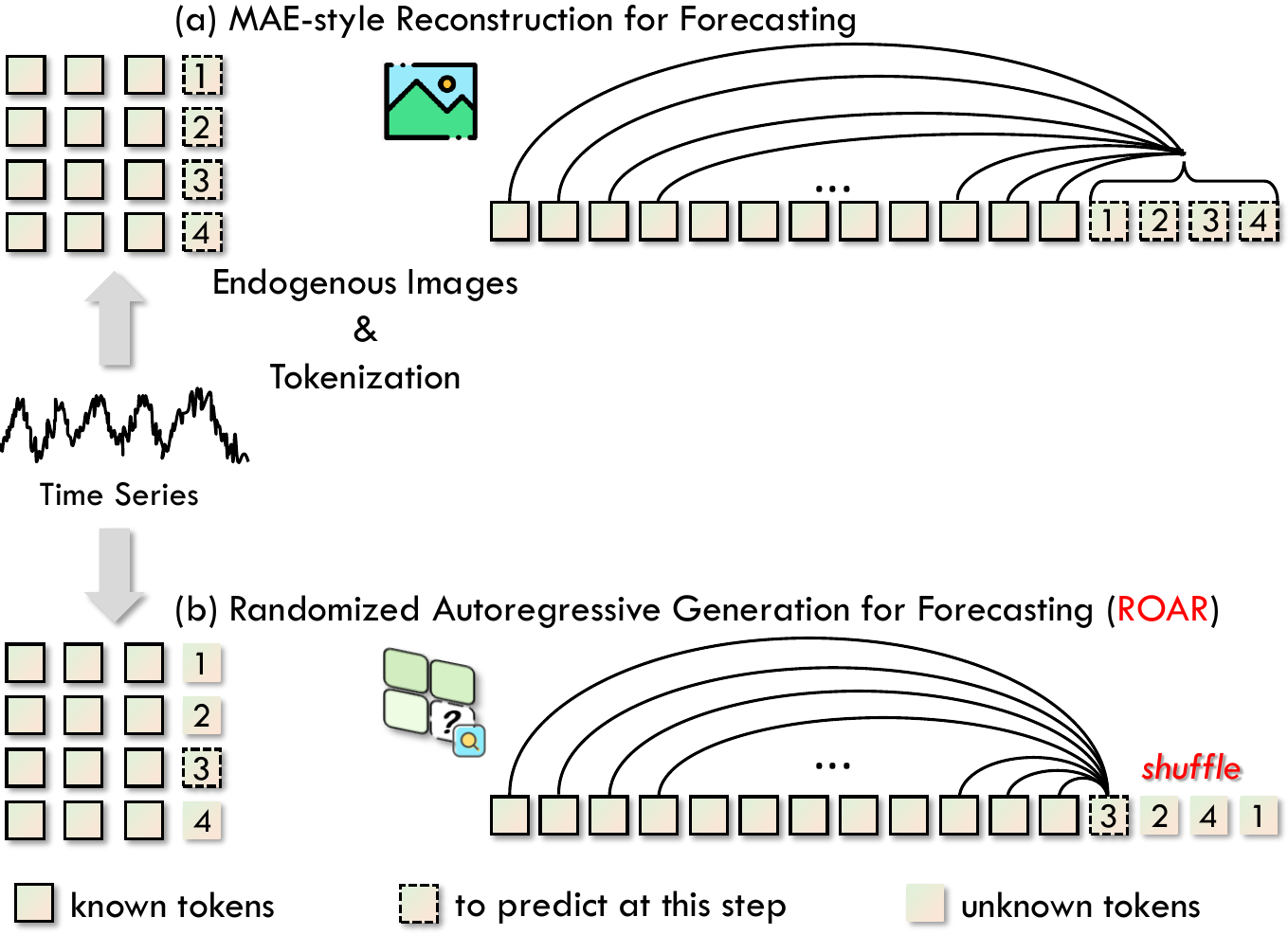}
    \caption{Conceptual comparison between (a) MAE-style reconstruction with a predefined visual-token prediction pattern and (b) ROAR training with sampled autoregressive serialization orders.}
    \label{fig:app_mae_roar}
\end{figure}

Figure~\ref{fig:app_mae_roar} contrasts the prediction structures of MAE-style visual forecasting and ROAR.
The former predicts future tokens in a fixed order, whereas ROAR samples serialization orders while retaining each token's physical position.

\subsection{History Normalization and Image Geometry}
\label{app:token_geometry}

ROAR applies a second, sample-wise normalization after dataset
standardization. For each sample and variable, the mean and variance use only
the $L$ observed values:
\begin{equation}
  \mu=\frac{1}{L}\sum_{t=1}^{L}x_t,\qquad
  s=\frac{\sqrt{\operatorname{Var}(X)+10^{-5}}}{0.4},\qquad
  \widetilde X=\frac{X-\mu}{s}.
  \label{eq:app_instance_normalization}
\end{equation}
Both $\mu$ and $s$ are detached from gradient computation. Predictions are
mapped back through $\hat Y=s\widetilde Y+\mu$ before the benchmark loss is
formed. Dataset standardization therefore defines the reported metric scale,
whereas sample-wise normalization controls the range presented to the visual
modules; neither stage uses future statistics.

For each variable, the normalized history is folded by its dominant period $P$
into a two-dimensional matrix:
\begin{equation}
  X_{\mathrm{2D}}[i,j]=\widetilde X[(j-1)P+i],
  \label{eq:app_fold}
\end{equation}
so the $j$-th period occupies the $j$-th column and observations at the same
phase of different periods share a row. For example, with hourly observations
and $P=24$, each column represents one day and each row represents a fixed hour.
Replicate padding is added only when the history or target length is not
divisible by $P$.

Bilinear interpolation maps the folded history to a visible image region, and
a zero-valued future region is appended on the right. For the 672-step-history
runs, these regions have sizes $224\times196$ and $224\times28$; for ETTh1 and
ETTh2, they have sizes $224\times192$ and $224\times32$. Both layouts produce a
$224\times224$ endogenous image. Repeating the grayscale image over three
channels provides the input shape expected by the visual modules without
introducing additional information.

\paragraph{Token geometry.}
A frozen history encoder maps the visible region to six or seven prefix
embeddings, depending on the tokenizer configuration. The future tokenizer
divides the future strip into four contiguous blocks and maps them to four
future latent vectors; the paired decoder maps these latents back to the future
strip. These internal visual blocks do not change the 672-step context or the
96-step forecasting target.
\subsection{Random-Order Token Predictor}
\label{app:randomized_training}

The predictor is a pre-norm Transformer encoder used with a causal mask. 
Each layer has multi-head self-attention, a GELU feed-forward network of width
$4d$, residual connections, and the dataset-specific dropout in
Table~\ref{tab:app_configurations}. Learned positional embeddings encode
physical token identity. If a history or future permutation is sampled, the
embedding and its physical-position index are permuted together; random
serialization therefore changes the factorization order without discarding
spatial identity.

During training, every example receives independently sampled history and
future-block permutations, matching the random-order predictor in the main
text. The causal mask prevents each serialized position from attending to any
later position in the sampled order. At evaluation, the history order is a
fixed seeded permutation (seed 0) and the four future blocks are generated in
left-to-right raster order. Evaluation is consequently deterministic for a
fixed checkpoint.

\subsection{Teacher-Forcing and Free-Running Objectives}
\label{app:dual_branch}

In the teacher-forced branch, the future latents are shifted by one position and the
predictor receives the ground-truth latent preceding each current target in
the sampled order. In the free-running branch, predicted latents are fed back
autoregressively. Both branches decode the predicted latents to the future
image and invert the image-to-series mapping. Writing each branch loss in its
mean-squared form, the implemented objective is the following specialization
of Equation~\ref{eq:loss} in the main text:
\begin{equation}
  \mathcal L_e=\lambda_{\mathrm{TF}}\mathcal L_{\mathrm{TF}}+
  \lambda_{\mathrm{FR},e}\mathcal L_{\mathrm{FR}},\qquad
  \lambda_{\mathrm{TF}}=1,\quad
  \lambda_{\mathrm{FR},e}=\lambda\min\!\left(1,\frac{e+1}{W_{\mathrm{FR}}}\right),
  \label{eq:app_training_objective}
\end{equation}
where the common factor $1/F$ relating MSE to the squared $\ell_2$ terms in
Equation~\ref{eq:loss} does not change the optimizer, and $\lambda$ and
$W_{\mathrm{FR}}$ are reported in
Table~\ref{tab:app_configurations}. Exchange uses
$\lambda=0$; its final training objective uses only the teacher-forced loss. This
dataset-specific setting is preserved in the corresponding ablations.

The history tokenizer, future tokenizer, and future decoder are loaded from
their selected checkpoints, set to evaluation mode, and frozen. Only the
autoregressive predictor is optimized with Adam to minimize MSE\@. Early stopping keeps
the checkpoint with the smallest validation loss using the patience listed in
Table~\ref{tab:app_configurations}. Python, NumPy, PyTorch, CUDA, data-loader,
and serialization randomness are initialized from the run seed.

\section{Exact Benchmark Configurations}
\label{app:benchmark_implementation}

Table~\ref{tab:app_configurations} transcribes the executed configurations
rather than nominal defaults. All rows use a $224\times224$ image, bilinear
interpolation, eight attention heads (four for ETTh1), six or seven history tokens, four future
latents, random training order, raster future evaluation order, and a frozen
continuous column tokenizer. Predictor capacity and optimization settings are
dataset specific because the number of training windows, variables, and
signal regularity differ substantially.
\begin{table*}[t]
  \caption{Exact configurations associated with the main-table ROAR entries.
  The tokenizer and predictor columns give hidden width and layer count $(d,l)$ for the frozen
  column tokenizer and trainable autoregressive predictor. FR gives the
  terminal free-running loss weight and its warm-up length in epochs.}
  \label{tab:app_configurations}
  \centering
  \scriptsize
  \setlength{\tabcolsep}{3.4pt}
  \resizebox{\textwidth}{!}{%
  \begin{tabular}{lccccccccc}
    \toprule
    Dataset & Tok. $(d,l)$ & Pred. $(d,l)$ & Heads & Dropout & Learning rate & Batch & Epochs/patience & FR weight/warm-up\\
    \midrule
    ETTh1       & $(128,2)$ & $(256,4)$  & 4 & 0.00 & $1.0{\times}10^{-3}$ &  128 & 100/10 & 0.25/8 \\
    ETTh2       & $(256,3)$ & $(256,5)$  & 8 & 0.00 & $3.75{\times}10^{-4}$ &   32 & 20/5  & 0.25/8\\
    ETTm1       & $(256,3)$ & $(128,1)$  & 8 & 0.10 & $9.0{\times}10^{-4}$ &   64 & 100/10 & 0.50/3\\
    ETTm2       & $(256,3)$ & $(128,2)$  & 8 & 0.30 & $1.0{\times}10^{-3}$ &  128 & 100/10 & 0.25/8\\
    Exchange    & $(256,3)$ & $(256,3)$  & 8 & 0.00 & $5.0{\times}10^{-4}$ &  128 & 100/10 & 0.00/0\\
    Weather     & $(128,2)$ & $(512,3)$  & 8 & 0.10 & $6.0{\times}10^{-4}$ &   64 & 20/5  & 0.25/8\\
    Solar       & $(256,3)$ & $(512,4)$  & 8 & 0.00 & $2.5{\times}10^{-4}$ & 1024 & 20/5  & 0.25/5\\
    Traffic     & $(256,3)$ & $(768,4)$  & 8 & 0.00 & $1.0{\times}10^{-4}$ & 2048 & 20/5  & 0.50/5\\
    Environment & $(384,3)$ & $(1024,4)$ & 8 & 0.30 & $1.5{\times}10^{-4}$ &   64 & 100/10 & 0.50/5\\
    Wind        & $(128,2)$ & $(128,2)$  & 8 & 0.05 & $1.0{\times}10^{-4}$ &   64 & 100/10 & 0.50/5\\
    \bottomrule
  \end{tabular}%
  }
\end{table*}

Batch size refers to items returned by the corresponding loader. For ETT, an
item contains all seven variables before the model flattens channels. For
custom datasets, an item contains one variable. This distinction explains why
large nominal batches for Solar and Traffic remain tractable and
prevents a misleading comparison of batch size across loaders.

\clearpage
\section{Detailed Forecasting Results}
\label{app:detailed_results}

The repeated-seed ROAR results in Table~\ref{tab:app_forecasting_results}
use identical architecture, optimization, tokenizer checkpoints, curricula,
and evaluation settings within each seed group.

Table~\ref{tab:app_all_model_horizons} organizes forecasting results by dataset, model, and
prediction horizon. Each horizon has separate MSE and MAE columns. The Average
entries for the eight datasets reproduce the main table.

\begin{table*}[t]
  \caption{Horizon-wise ROAR results. Values
  are measured on the training-standardized scale. Each entry is the mean
  $\pm$ sample standard deviation over three seeds.}
  \label{tab:app_forecasting_results}
  \centering
  \scriptsize
  \setlength{\tabcolsep}{5.2pt}
  \begin{tabular}{llccccc}
    \toprule
    Dataset ($n$) & Metric & $H=96$ & $H=192$ & $H=336$ & $H=720$ & Average \\
    \midrule
    \multirow{2}{*}{ETTm1 (3)}
      & MSE & $0.2886{\pm}0.0031$ & $0.3286{\pm}0.0025$ & $0.3593{\pm}0.0024$ & $0.4139{\pm}0.0031$ & $0.3476{\pm}0.0016$ \\
      & MAE & $0.3476{\pm}0.0012$ & $0.3728{\pm}0.0006$ & $0.3935{\pm}0.0003$ & $0.4242{\pm}0.0009$ & $0.3845{\pm}0.0002$ \\
    \multirow{2}{*}{ETTm2 (3)}
      & MSE & $0.1921{\pm}0.0012$ & $0.2435{\pm}0.0028$ & $0.2922{\pm}0.0029$ & $0.3747{\pm}0.0025$ & $0.2756{\pm}0.0022$ \\
      & MAE & $0.2805{\pm}0.0009$ & $0.3129{\pm}0.0016$ & $0.3436{\pm}0.0021$ & $0.3941{\pm}0.0034$ & $0.3328{\pm}0.0020$ \\
    \multirow{2}{*}{ETTh1 (3)}
      & MSE & $0.3660{\pm}0.0055$ & $0.3881{\pm}0.0038$ & $0.3997{\pm}0.0038$ & $0.4130{\pm}0.0067$ & $0.3917{\pm}0.0045$ \\
      & MAE & $0.4061{\pm}0.0044$ & $0.4221{\pm}0.0032$ & $0.4309{\pm}0.0027$ & $0.4462{\pm}0.0051$ & $0.4263{\pm}0.0033$ \\
    \multirow{2}{*}{ETTh2 (3)}
      & MSE & $0.2984{\pm}0.0040$ & $0.3559{\pm}0.0021$ & $0.3820{\pm}0.0021$ & $0.4130{\pm}0.0114$ & $0.3623{\pm}0.0021$ \\
      & MAE & $0.3570{\pm}0.0022$ & $0.3927{\pm}0.0005$ & $0.4154{\pm}0.0026$ & $0.4440{\pm}0.0080$ & $0.4023{\pm}0.0021$ \\
    \multirow{2}{*}{Exchange (3)}
      & MSE & $0.0900{\pm}0.0027$ & $0.1845{\pm}0.0047$ & $0.3341{\pm}0.0114$ & $0.7016{\pm}0.0904$ & $0.3275{\pm}0.0260$ \\
      & MAE & $0.2148{\pm}0.0023$ & $0.3110{\pm}0.0038$ & $0.4207{\pm}0.0076$ & $0.6223{\pm}0.0516$ & $0.3922{\pm}0.0153$ \\
    \multirow{2}{*}{Weather (3)}
      & MSE & $0.1717{\pm}0.0016$ & $0.2121{\pm}0.0020$ & $0.2588{\pm}0.0028$ & $0.3256{\pm}0.0040$ & $0.2421{\pm}0.0020$ \\
      & MAE & $0.2289{\pm}0.0012$ & $0.2632{\pm}0.0016$ & $0.2980{\pm}0.0022$ & $0.3430{\pm}0.0031$ & $0.2833{\pm}0.0018$ \\
    \multirow{2}{*}{Solar (3)}
      & MSE & $0.1915{\pm}0.0032$ & $0.2074{\pm}0.0024$ & $0.2192{\pm}0.0013$ & $0.2360{\pm}0.0026$ & $0.2135{\pm}0.0008$ \\
      & MAE & $0.2442{\pm}0.0012$ & $0.2559{\pm}0.0022$ & $0.2661{\pm}0.0035$ & $0.2808{\pm}0.0058$ & $0.2617{\pm}0.0029$ \\
    \multirow{2}{*}{Traffic (3)}
      & MSE & $0.3898{\pm}0.0018$ & $0.4068{\pm}0.0020$ & $0.4238{\pm}0.0024$ & $0.4653{\pm}0.0028$ & $0.4214{\pm}0.0022$ \\
      & MAE & $0.2771{\pm}0.0011$ & $0.2838{\pm}0.0010$ & $0.2913{\pm}0.0010$ & $0.3128{\pm}0.0011$ & $0.2913{\pm}0.0010$ \\
    \multirow{2}{*}{Environment (3)}
      & MSE & $0.2578{\pm}0.0017$ & $0.2508{\pm}0.0017$ & $0.2414{\pm}0.0015$ & $0.2386{\pm}0.0011$ & $0.2471{\pm}0.0015$ \\
      & MAE & $0.3651{\pm}0.0019$ & $0.3618{\pm}0.0020$ & $0.3580{\pm}0.0019$ & $0.3569{\pm}0.0027$ & $0.3605{\pm}0.0017$ \\
    \multirow{2}{*}{Wind (3)}
      & MSE & $0.9017{\pm}0.0056$ & $1.0692{\pm}0.0087$ & $1.2082{\pm}0.0088$ & $1.3399{\pm}0.0057$ & $1.1298{\pm}0.0068$ \\
      & MAE & $0.6573{\pm}0.0037$ & $0.7441{\pm}0.0044$ & $0.8073{\pm}0.0041$ & $0.8617{\pm}0.0031$ & $0.7676{\pm}0.0038$ \\
    \bottomrule
  \end{tabular}
\end{table*}

\begin{table}[!t]
% Landscape table; each printed page keeps the same model order and metric columns.
\begingroup
\centering
\fontsize{7.4}{8.7}\selectfont
\setlength{\tabcolsep}{1.0pt}
\renewcommand{\arraystretch}{1.05}
\captionsetup{type=table}
\caption{Full-shot forecasting results by dataset and prediction horizon.}
\label{tab:app_all_model_horizons}
\begin{adjustbox}{scale=0.90,max width=0.90\linewidth,center}
\begin{tabular}{@{}cc|*{9}{cc|}cc@{}}
\toprule
Dataset & $H$ & \multicolumn{2}{c|}{\textbf{ROAR}} & \multicolumn{2}{c|}{VisionTS} & \multicolumn{2}{c|}{TimeLLM} & \multicolumn{2}{c|}{TimeMixer} & \multicolumn{2}{c|}{TimeTK} & \multicolumn{2}{c|}{Timer-XL} & \multicolumn{2}{c|}{AutoHFormer} & \multicolumn{2}{c|}{iTransformer} & \multicolumn{2}{c|}{PatchTST} & \multicolumn{2}{c}{TimesNet} \\
\cmidrule(lr){3-4}\cmidrule(lr){5-6}\cmidrule(lr){7-8}\cmidrule(lr){9-10}\cmidrule(lr){11-12}\cmidrule(lr){13-14}\cmidrule(lr){15-16}\cmidrule(lr){17-18}\cmidrule(lr){19-20}\cmidrule(lr){21-22}
& & MSE & MAE & MSE & MAE & MSE & MAE & MSE & MAE & MSE & MAE & MSE & MAE & MSE & MAE & MSE & MAE & MSE & MAE & MSE & MAE \\
\midrule
\multirow{5}{*}{\rotatebox[origin=c]{90}{ETTm1}} & 96 & 0.2886 & 0.3476 & \textbf{0.2879} & \textbf{0.3327} & 0.3004 & 0.3575 & 0.320 & 0.366 & 0.3061 & 0.3563 & 0.292 & 0.348 & 0.2923 & 0.3520 & 0.319 & 0.372 & 0.294 & 0.354 & 0.338 & 0.375 \\
 & 192 & \textbf{0.3286} & 0.3728 & 0.3320 & \textbf{0.3612} & 0.3435 & 0.3838 & 0.367 & 0.394 & 0.3525 & 0.3839 & 0.337 & 0.377 & 0.3303 & 0.3756 & 0.358 & 0.395 & 0.335 & 0.380 & 0.371 & 0.387 \\
 & 336 & \textbf{0.3593} & 0.3935 & 0.3691 & \textbf{0.3868} & 0.3771 & 0.4063 & 0.404 & 0.416 & 0.3880 & 0.4060 & 0.376 & 0.401 & 0.3618 & 0.3945 & 0.394 & 0.416 & 0.372 & 0.402 & 0.410 & 0.411 \\
 & 720 & \textbf{0.4139} & 0.4242 & 0.4487 & 0.4323 & 0.4419 & 0.4442 & 0.474 & 0.454 & 0.4622 & 0.4470 & 0.455 & 0.444 & 0.4162 & \textbf{0.4223} & 0.465 & 0.453 & 0.429 & 0.435 & 0.478 & 0.450 \\
\cmidrule(lr){2-22}
 & Avg & \textbf{0.348} & 0.385 & 0.359 & \textbf{0.378} & 0.366 & 0.398 & 0.391 & 0.408 & 0.377 & 0.398 & 0.365 & 0.393 & 0.350 & 0.386 & 0.384 & 0.409 & 0.358 & 0.393 & 0.399 & 0.406 \\
\midrule
\multirow{5}{*}{\rotatebox[origin=c]{90}{ETTm2}} & 96 & 0.1921 & 0.2805 & \textbf{0.1749} & 0.2626 & 0.1817 & 0.2691 & 0.181 & 0.267 & 0.2352 & 0.3186 & 0.176 & \textbf{0.258} & 0.1767 & 0.2667 & 0.185 & 0.275 & 0.177 & 0.266 & 0.187 & 0.267 \\
 & 192 & 0.2435 & 0.3129 & 0.2407 & 0.3085 & 0.2396 & 0.3070 & 0.245 & 0.310 & 0.2815 & 0.3466 & 0.244 & \textbf{0.299} & \textbf{0.2351} & 0.3066 & 0.247 & 0.316 & 0.239 & 0.308 & 0.249 & 0.309 \\
 & 336 & 0.2922 & 0.3436 & 0.3068 & 0.3520 & 0.3012 & 0.3454 & 0.304 & 0.351 & 0.3277 & 0.3730 & 0.291 & \textbf{0.338} & \textbf{0.2902} & 0.3431 & 0.302 & 0.353 & 0.291 & 0.345 & 0.321 & 0.351 \\
 & 720 & \textbf{0.3747} & \textbf{0.3941} & 0.4050 & 0.4141 & 0.4028 & 0.4042 & 0.424 & 0.425 & 0.4049 & 0.4172 & 0.381 & 0.397 & 0.3841 & 0.4010 & 0.404 & 0.415 & 0.383 & 0.404 & 0.497 & 0.403 \\
\cmidrule(lr){2-22}
  & Avg & 0.276 & 0.333 & 0.282 & 0.334 & 0.281 & 0.331 & 0.289 & 0.338 & 0.312 & 0.364 & 0.273 & \textbf{0.323} & \textbf{0.272} & 0.329 & 0.285 & 0.340 & 0.273 & 0.331 & 0.314 & 0.333 \\
\midrule
\multirow{5}{*}{\rotatebox[origin=c]{90}{Exchange}} & 96 & \textbf{0.0900} & 0.2148 & 0.0918 & \textbf{0.2144} & 0.1257 & 0.2546 & 0.1139 & 0.2476 & 0.1008 & 0.2285 & 0.1620 & 0.2818 & 0.1053 & 0.2332 & 0.1206 & 0.2501 & 0.0956 & 0.2191 & 0.2498 & 0.3749 \\
 & 192 & \textbf{0.1845} & \textbf{0.3110} & 0.1937 & 0.3180 & 0.2303 & 0.3468 & 0.2445 & 0.3632 & 0.1917 & 0.3157 & 0.3515 & 0.4237 & 0.2000 & 0.3232 & 0.2202 & 0.3359 & 0.2001 & 0.3214 & 0.4226 & 0.4780 \\
 & 336 & \textbf{0.3341} & \textbf{0.4207} & 0.3708 & 0.4469 & 0.3969 & 0.4644 & 0.4849 & 0.5152 & 0.3542 & 0.4354 & 0.7156 & 0.6218 & 0.3773 & 0.4492 & 0.4152 & 0.4631 & 0.3782 & 0.4509 & 0.7914 & 0.6396 \\
 & 720 & \textbf{0.7016} & \textbf{0.6223} & 0.8522 & 0.6991 & 1.0130 & 0.7698 & 1.1250 & 0.8179 & 0.7956 & 0.6622 & 2.1745 & 1.1181 & 1.0521 & 0.7827 & 0.9308 & 0.7205 & 0.9700 & 0.7447 & 2.5084 & 1.1422 \\
\cmidrule(lr){2-22}
 & Avg & \textbf{0.328} & \textbf{0.392} & 0.377 & 0.420 & 0.441 & 0.459 & 0.492 & 0.486 & 0.361 & 0.410 & 0.851 & 0.611 & 0.434 & 0.447 & 0.422 & 0.442 & 0.411 & 0.434 & 0.993 & 0.659 \\
\midrule
\multirow{5}{*}{\rotatebox[origin=c]{90}{Weather}} & 96 & 0.1717 & 0.2289 & \textbf{0.1413} & \textbf{0.1881} & 0.1647 & 0.2187 & 0.149 & 0.203 & 0.1589 & 0.2129 & 0.1751 & 0.2274 & 0.1534 & 0.2045 & 0.170 & 0.223 & 0.149 & 0.202 & 0.169 & 0.228 \\
 & 192 & 0.2121 & 0.2632 & \textbf{0.1869} & \textbf{0.2319} & 0.2087 & 0.2585 & 0.197 & 0.247 & 0.2051 & 0.2549 & 0.2272 & 0.2714 & 0.2011 & 0.2484 & 0.218 & 0.263 & 0.196 & 0.247 & 0.222 & 0.269 \\
 & 336 & 0.2588 & 0.2980 & \textbf{0.2390} & \textbf{0.2731} & 0.2581 & 0.2980 & 0.247 & 0.285 & 0.2549 & 0.2930 & 0.2832 & 0.3125 & 0.2534 & 0.2889 & 0.274 & 0.302 & 0.249 & 0.287 & 0.290 & 0.310 \\
 & 720 & 0.3256 & 0.3430 & \textbf{0.3127} & \textbf{0.3241} & 0.3286 & 0.3502 & 0.319 & 0.335 & 0.3276 & 0.3435 & 0.3473 & 0.3563 & 0.3267 & 0.3423 & 0.352 & 0.354 & 0.321 & 0.339 & 0.376 & 0.364 \\
\cmidrule(lr){2-22}
 & Avg & 0.242 & 0.283 & \textbf{0.220} & \textbf{0.254} & 0.240 & 0.281 & 0.228 & 0.268 & 0.237 & 0.276 & 0.258 & 0.292 & 0.234 & 0.271 & 0.254 & 0.286 & 0.229 & 0.269 & 0.264 & 0.293 \\
\midrule
\multirow{5}{*}{\rotatebox[origin=c]{90}{Solar}} & 96 & 0.1915 & 0.2442 & 0.2241 & 0.2256 & 0.1961 & 0.2698 & 0.1794 & 0.2426 & 0.1971 & 0.2366 & 0.1989 & \textbf{0.2116} & \textbf{0.1711} & 0.2406 & 0.1874 & 0.2606 & 0.1744 & 0.2324 & 0.1800 & 0.2720 \\
 & 192 & 0.2074 & 0.2559 & 0.2574 & 0.2468 & 0.2222 & 0.2926 & 0.1981 & 0.2567 & 0.2188 & 0.2541 & 0.2283 & \textbf{0.2328} & \textbf{0.1939} & 0.2587 & 0.2080 & 0.2750 & 0.1955 & 0.2493 & 0.1990 & 0.2860 \\
 & 336 & 0.2192 & 0.2661 & 0.2805 & 0.2621 & 0.2459 & 0.3133 & 0.2147 & 0.2700 & 0.2346 & 0.2667 & 0.2520 & \textbf{0.2484} & \textbf{0.2117} & 0.2729 & 0.2245 & 0.2859 & 0.2155 & 0.2644 & 0.2200 & 0.3010 \\
 & 720 & \textbf{0.2360} & 0.2808 & 0.2987 & 0.2776 & 0.2892 & 0.3534 & 0.2462 & 0.2916 & 0.2562 & 0.2804 & 0.2647 & \textbf{0.2586} & 0.2379 & 0.2902 & 0.2406 & 0.2963 & 0.2489 & 0.2869 & 0.2510 & 0.3210 \\
\cmidrule(lr){2-22}
 & Avg & 0.214 & 0.262 & 0.265 & 0.253 & 0.238 & 0.307 & 0.210 & 0.265 & 0.227 & 0.259 & 0.236 & \textbf{0.238} & \textbf{0.204} & 0.266 & 0.215 & 0.279 & 0.209 & 0.258 & 0.213 & 0.295 \\
\midrule
\multirow{5}{*}{\rotatebox[origin=c]{90}{Traffic}} & 96 & 0.3898 & 0.2771 & 0.3676 & 0.2411 & 0.3822 & 0.2931 & 0.360 & 0.255 & 0.4856 & 0.3600 & 0.3736 & \textbf{0.2341} & 0.3999 & 0.2982 & \textbf{0.351} & 0.257 & 0.359 & 0.255 & 0.593 & 0.315 \\
 & 192 & 0.4068 & 0.2838 & 0.3908 & 0.2520 & 0.4029 & 0.3097 & 0.380 & 0.263 & 0.4933 & 0.3619 & 0.3939 & \textbf{0.2455} & 0.4084 & 0.3009 & \textbf{0.374} & 0.266 & 0.377 & 0.265 & 0.596 & 0.317 \\
 & 336 & 0.4238 & 0.2913 & 0.4100 & 0.2630 & 0.4285 & 0.3312 & 0.396 & 0.272 & 0.5041 & 0.3652 & 0.4107 & \textbf{0.2560} & 0.4221 & 0.3080 & \textbf{0.392} & 0.274 & 0.393 & 0.276 & 0.600 & 0.319 \\
 & 720 & 0.4653 & 0.3128 & 0.4565 & 0.2891 & 0.4994 & 0.3815 & 0.435 & 0.296 & 0.5399 & 0.3786 & 0.4508 & \textbf{0.2807} & 0.4607 & 0.3280 & \textbf{0.433} & 0.291 & 0.436 & 0.305 & 0.619 & 0.335 \\
\cmidrule(lr){2-22}
 & Avg & 0.421 & 0.291 & 0.406 & 0.261 & 0.428 & 0.329 & 0.393 & 0.272 & 0.506 & 0.366 & 0.407 & \textbf{0.254} & 0.423 & 0.309 & \textbf{0.388} & 0.272 & 0.391 & 0.275 & 0.602 & 0.322 \\
\midrule
\multirow{5}{*}{\rotatebox[origin=c]{90}{Environment}} & 96 & \textbf{0.2578} & 0.3651 & 0.2603 & \textbf{0.3626} & 0.2825 & 0.3782 & 0.2610 & 0.3702 & 0.2659 & 0.3712 & 0.2846 & 0.3885 & 0.2697 & 0.3665 & 0.3071 & 0.4125 & 0.2808 & 0.3897 & 0.2688 & 0.3690 \\
 & 192 & \textbf{0.2508} & \textbf{0.3618} & 0.2582 & 0.3710 & 0.2733 & 0.3742 & 0.2554 & 0.3688 & 0.2589 & 0.3686 & 0.2985 & 0.4036 & 0.2618 & 0.3628 & 0.3076 & 0.4149 & 0.2726 & 0.3857 & 0.2626 & 0.3676 \\
 & 336 & \textbf{0.2414} & \textbf{0.3580} & 0.2709 & 0.3952 & 0.2625 & 0.3692 & 0.2484 & 0.3681 & 0.2497 & 0.3649 & 0.2814 & 0.3915 & 0.2540 & 0.3594 & 0.2988 & 0.4097 & 0.2630 & 0.3823 & 0.2523 & 0.3632 \\
 & 720 & \textbf{0.2386} & 0.3569 & 0.2942 & 0.4221 & 0.2557 & 0.3652 & 0.2504 & 0.3740 & 0.2461 & 0.3647 & 0.2703 & 0.3849 & 0.2473 & \textbf{0.3566} & 0.3063 & 0.4171 & 0.2547 & 0.3794 & 0.2489 & 0.3635 \\
\cmidrule(lr){2-22}
 & Avg & \textbf{0.247} & \textbf{0.360} & 0.271 & 0.388 & 0.268 & 0.372 & 0.254 & 0.370 & 0.255 & 0.367 & 0.284 & 0.392 & 0.258 & 0.361 & 0.305 & 0.414 & 0.268 & 0.384 & 0.258 & 0.366 \\
\midrule
\multirow{5}{*}{\rotatebox[origin=c]{90}{Wind}} & 96 & 0.9017 & 0.6573 & \textbf{0.8908} & \textbf{0.6418} & 0.9408 & 0.6863 & 1.1508 & 0.7320 & 0.9288 & 0.6619 & 0.9959 & 0.6872 & 0.9447 & 0.6747 & 1.2385 & 0.7707 & 0.9003 & 0.6641 & 1.0703 & 0.7109 \\
 & 192 & \textbf{1.0692} & 0.7441 & 1.0786 & \textbf{0.7402} & 1.1041 & 0.7630 & 1.3643 & 0.8286 & 1.0929 & 0.7465 & 1.2211 & 0.7897 & 1.1220 & 0.7599 & 1.4775 & 0.8687 & 1.0862 & 0.7538 & 1.2521 & 0.7892 \\
 & 336 & \textbf{1.2082} & \textbf{0.8073} & 1.2350 & 0.8151 & 1.2462 & 0.8232 & 1.4848 & 0.8835 & 1.2297 & 0.8092 & 1.3664 & 0.8527 & 1.2590 & 0.8194 & 1.6044 & 0.9205 & 1.2277 & 0.8160 & 1.3993 & 0.8486 \\
 & 720 & \textbf{1.3399} & \textbf{0.8617} & 1.3978 & 0.8831 & 1.3642 & 0.8702 & 1.5492 & 0.9174 & 1.3604 & 0.8646 & 1.4563 & 0.8921 & 1.3659 & 0.8649 & 1.6894 & 0.9572 & 1.3451 & 0.8654 & 1.4971 & 0.8889 \\
\cmidrule(lr){2-22}
 & Avg & \textbf{1.130} & \textbf{0.768} & 1.151 & 0.770 & 1.164 & 0.786 & 1.387 & 0.840 & 1.153 & 0.771 & 1.260 & 0.805 & 1.173 & 0.780 & 1.502 & 0.879 & 1.140 & 0.775 & 1.305 & 0.809 \\
\midrule
\multicolumn{2}{c|}{$1^{\text{st}}$ Count} & \multicolumn{2}{c|}{\textbf{24}} & \multicolumn{2}{c|}{\textbf{18}} & \multicolumn{2}{c|}{\textbf{0}} & \multicolumn{2}{c|}{\textbf{0}} & \multicolumn{2}{c|}{\textbf{0}} & \multicolumn{2}{c|}{\textbf{11}} & \multicolumn{2}{c|}{\textbf{7}} & \multicolumn{2}{c|}{\textbf{4}} & \multicolumn{2}{c|}{\textbf{0}} & \multicolumn{2}{c}{\textbf{0}} \\
\bottomrule
\end{tabular}
\end{adjustbox}
\endgroup

\end{table}

\subsection{Horizon Dependence}
\label{app:horizon_degradation}

From $H=96$ to $H=720$, MSE changes by $+43.4\%$ on ETTm1,
$+95.1\%$ on ETTm2, $+12.8\%$ on ETTh1, $+38.4\%$ on ETTh2,
$+679.6\%$ on Exchange, $+89.6\%$ on Weather,
$+23.2\%$ on Solar, $+19.4\%$ on Traffic,
$-7.4\%$ on Environment, and $+48.6\%$ on Wind. Exchange is the most
challenging case: at $H=720$, it has both the largest relative degradation and
the largest seed standard deviation. Traffic and Solar show much milder
relative growth.

Environment is the exception to monotonic degradation. Its MSE decreases from
0.2578 to 0.2386 as the evaluated horizon grows. Because each horizon has its
own set of valid forecast origins, this observation should not be interpreted
as evidence that recursion intrinsically improves accuracy. It indicates that
the daily Environment test segments evaluated at longer horizons are, on
average, easier under the present split. We therefore report all horizon
values rather than fitting or claiming a universal error-growth law.

\subsection{Random-Seed Stability}
\label{app:seed_stability}

All eight main-table datasets have repeated runs with an exact
configuration match. Supplementary ETTh1 uses seeds 2021, 2023, and 2025, and ETTh2 uses seeds
2023, 2031, and 2038; ETTm1, ETTm2, Exchange, Weather, Solar, Traffic, Environment,
and Wind use three
seeds (2021, 2023, and 2025). The
average-MSE sample standard deviation is largest for Exchange (0.0260),
followed by Wind (0.0068) and ETTh1 (0.0045); the remaining repeated groups
are below 0.003. Every reported group has $n=3$; the seed identities are listed
explicitly because ETTh2 uses a different triplet.

\begin{figure*}[!htb]
  \centering
  \includegraphics[width=1.\linewidth]{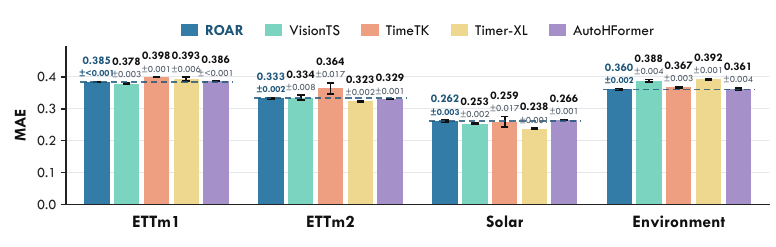}
  \Description{Grouped bars with error bars showing the four-horizon average MAE of five models on ETTm1, ETTm2, Solar, and Environment.}
  \caption{Robustness to random seeds in MAE, the counterpart of Figure~\ref{fig:robust}. 
  Each bar is the four-horizon average over three training seeds and the error bar is one sample standard deviation; the dashed line marks the mean of ROAR.}
  \label{fig:app_robust_mae}
\end{figure*}

Figure~\ref{fig:app_robust_mae} is the MAE counterpart of
Figure~\ref{fig:robust} in the main text, on the same four datasets and the same five models. 
The ordering of the seed spreads matches the MSE panels:
ROAR stays below 0.003 everywhere, whereas VisionTS reaches 0.008 on ETTm2 and TimeTK reaches 0.017.

\subsection{Extended-Horizon Evaluation}
\label{app:extended_horizons}

Table~\ref{tab:ultra} evaluates the same checkpoints at
$H\in\{1080,1440,1800,2160\}$, corresponding to 12, 15, 19, and 23 recursive
96-step calls. No ground-truth future block is introduced between calls.
Exchange has valid test windows through 1440 but not through 1800 or 2160.
Among the nine datasets in Table~\ref{tab:ultra}, ROAR obtains lower MSE than VisionTS on eight datasets at both 1080 and 1440. Excluding unavailable Exchange entries,
ROAR obtains lower MSE on all eight datasets at 1800 and 2160. Weather is the exceptions at the two shorter extended horizons.

\begin{table}[!t]
    \renewcommand{\arraystretch}{0.85}
    \setlength{\tabcolsep}{4pt}
    \centering
    \caption{Ultra-long-horizon results.
    Best and second-best results are marked in \textbf{bold} and \underline{underlined}, respectively.
    \label{tab:ultra}
    }
    \begin{tabular}{c|c|cc|cc|cc|cc}

    \toprule[1.5pt]

    \multicolumn{1}{c}{\multirow{3}{*}{\scalebox{0.7}{Datasets}}} & \multicolumn{1}{c}{\multirow{3}{*}{\scalebox{0.7}{Horizon}}} & \multicolumn{2}{c}{\scalebox{0.7}{\icon ROAR}} & \multicolumn{2}{c}{\scalebox{0.7}{VisionTS}} & \multicolumn{2}{c}{\scalebox{0.7}{Timer-XL}} & \multicolumn{2}{c}{\scalebox{0.7}{AutoHFormer}} \\

    \multicolumn{1}{c}{} & \multicolumn{1}{c}{} & \multicolumn{2}{c}{\scalebox{0.8}{(\textbf{Ours})}} & \multicolumn{2}{c}{\scalebox{0.8}{ \citeyearpar{visionts}}} & \multicolumn{2}{c}{\scalebox{0.8}{ \citeyearpar{timerxl}}} & \multicolumn{2}{c}{\scalebox{0.8}{ \citeyearpar{autohformer}}} \\

    \cmidrule(lr){3-4} \cmidrule(lr){5-6} \cmidrule(lr){7-8} \cmidrule(lr){9-10}

    \multicolumn{1}{c}{} & \multicolumn{1}{c}{} & \scalebox{0.7}{MSE} & \scalebox{0.7}{MAE} & \scalebox{0.7}{MSE} & \scalebox{0.7}{MAE} & \scalebox{0.7}{MSE} & \scalebox{0.7}{MAE} & \scalebox{0.7}{MSE} & \scalebox{0.7}{MAE} \\

    \midrule

    \multirow{4}{*}{\scalebox{0.75}{ETTh1}} & \scalebox{0.75}{1080} & \textbf{\scalebox{0.75}{0.441}} & \underline{\scalebox{0.75}{0.468}} & \underline{\scalebox{0.75}{0.443}} & \textbf{\scalebox{0.75}{0.460}} & \scalebox{0.75}{0.563} & \scalebox{0.75}{0.533} & \scalebox{0.75}{0.498} & \scalebox{0.75}{0.506} \\
         & \scalebox{0.75}{1440} & \textbf{\scalebox{0.75}{0.476}} & \underline{\scalebox{0.75}{0.493}} & \underline{\scalebox{0.75}{0.484}} & \textbf{\scalebox{0.75}{0.488}} & \scalebox{0.75}{0.603} & \scalebox{0.75}{0.573} & \scalebox{0.75}{0.564} & \scalebox{0.75}{0.546} \\
         & \scalebox{0.75}{1800} & \textbf{\scalebox{0.75}{0.527}} & \underline{\scalebox{0.75}{0.528}} & \underline{\scalebox{0.75}{0.531}} & \textbf{\scalebox{0.75}{0.519}} & \scalebox{0.75}{0.735} & \scalebox{0.75}{0.627} & \scalebox{0.75}{0.657} & \scalebox{0.75}{0.595} \\
         & \scalebox{0.75}{2160} & \textbf{\scalebox{0.75}{0.582}} & \underline{\scalebox{0.75}{0.566}} & \underline{\scalebox{0.75}{0.584}} & \textbf{\scalebox{0.75}{0.553}} & \scalebox{0.75}{0.848} & \scalebox{0.75}{0.685} & \scalebox{0.75}{0.758} & \scalebox{0.75}{0.647} \\
    \midrule

    \multirow{4}{*}{\scalebox{0.75}{ETTh2}} & \scalebox{0.75}{1080} & \textbf{\scalebox{0.75}{0.465}} & \textbf{\scalebox{0.75}{0.479}} & \underline{\scalebox{0.75}{0.495}} & \underline{\scalebox{0.75}{0.496}} & \scalebox{0.75}{0.507} & \scalebox{0.75}{0.503} & \scalebox{0.75}{0.534} & \scalebox{0.75}{0.522} \\
         & \scalebox{0.75}{1440} & \textbf{\scalebox{0.75}{0.514}} & \textbf{\scalebox{0.75}{0.506}} & \scalebox{0.75}{0.570} & \scalebox{0.75}{0.531} & \underline{\scalebox{0.75}{0.543}} & \underline{\scalebox{0.75}{0.525}} & \scalebox{0.75}{0.608} & \scalebox{0.75}{0.559} \\
         & \scalebox{0.75}{1800} & \textbf{\scalebox{0.75}{0.549}} & \textbf{\scalebox{0.75}{0.523}} & \scalebox{0.75}{0.615} & \underline{\scalebox{0.75}{0.550}} & \underline{\scalebox{0.75}{0.590}} & \underline{\scalebox{0.75}{0.550}} & \scalebox{0.75}{0.665} & \scalebox{0.75}{0.585} \\
         & \scalebox{0.75}{2160} & \textbf{\scalebox{0.75}{0.580}} & \textbf{\scalebox{0.75}{0.539}} & \scalebox{0.75}{0.671} & \underline{\scalebox{0.75}{0.575}} & \underline{\scalebox{0.75}{0.643}} & \scalebox{0.75}{0.576} & \scalebox{0.75}{0.686} & \scalebox{0.75}{0.596} \\
    \midrule

    \multirow{4}{*}{\scalebox{0.75}{ETTm1}} & \scalebox{0.75}{1080} & \underline{\scalebox{0.75}{0.447}} & \underline{\scalebox{0.75}{0.441}} & \scalebox{0.75}{0.466} & \scalebox{0.75}{0.443} & \scalebox{0.75}{0.497} & \scalebox{0.75}{0.474} & \textbf{\scalebox{0.75}{0.446}} & \textbf{\scalebox{0.75}{0.438}} \\
         & \scalebox{0.75}{1440} & \underline{\scalebox{0.75}{0.468}} & \underline{\scalebox{0.75}{0.450}} & \scalebox{0.75}{0.490} & \scalebox{0.75}{0.458} & \scalebox{0.75}{0.514} & \scalebox{0.75}{0.483} & \textbf{\scalebox{0.75}{0.465}} & \textbf{\scalebox{0.75}{0.448}} \\
         & \scalebox{0.75}{1800} & \underline{\scalebox{0.75}{0.485}} & \underline{\scalebox{0.75}{0.457}} & \scalebox{0.75}{0.509} & \scalebox{0.75}{0.470} & \scalebox{0.75}{0.528} & \scalebox{0.75}{0.490} & \textbf{\scalebox{0.75}{0.482}} & \textbf{\scalebox{0.75}{0.456}} \\
         & \scalebox{0.75}{2160} & \underline{\scalebox{0.75}{0.492}} & \underline{\scalebox{0.75}{0.461}} & \scalebox{0.75}{0.516} & \scalebox{0.75}{0.480} & \scalebox{0.75}{0.532} & \scalebox{0.75}{0.496} & \textbf{\scalebox{0.75}{0.482}} & \textbf{\scalebox{0.75}{0.460}} \\
    \midrule

    \multirow{4}{*}{\scalebox{0.75}{ETTm2}} & \scalebox{0.75}{1080} & \textbf{\scalebox{0.75}{0.416}} & \textbf{\scalebox{0.75}{0.425}} & \scalebox{0.75}{0.466} & \scalebox{0.75}{0.455} & \scalebox{0.75}{0.507} & \scalebox{0.75}{0.503} & \underline{\scalebox{0.75}{0.432}} & \underline{\scalebox{0.75}{0.434}} \\
         & \scalebox{0.75}{1440} & \textbf{\scalebox{0.75}{0.425}} & \textbf{\scalebox{0.75}{0.436}} & \scalebox{0.75}{0.475} & \scalebox{0.75}{0.467} & \scalebox{0.75}{0.543} & \scalebox{0.75}{0.524} & \underline{\scalebox{0.75}{0.445}} & \underline{\scalebox{0.75}{0.448}} \\
         & \scalebox{0.75}{1800} & \textbf{\scalebox{0.75}{0.419}} & \textbf{\scalebox{0.75}{0.437}} & \scalebox{0.75}{0.468} & \scalebox{0.75}{0.468} & \scalebox{0.75}{0.590} & \scalebox{0.75}{0.550} & \underline{\scalebox{0.75}{0.445}} & \underline{\scalebox{0.75}{0.453}} \\
         & \scalebox{0.75}{2160} & \textbf{\scalebox{0.75}{0.422}} & \textbf{\scalebox{0.75}{0.440}} & \scalebox{0.75}{0.471} & \scalebox{0.75}{0.471} & \scalebox{0.75}{0.643} & \scalebox{0.75}{0.576} & \underline{\scalebox{0.75}{0.451}} & \underline{\scalebox{0.75}{0.458}} \\
    \midrule

    \multirow{4}{*}{\scalebox{0.75}{Exchange}} & \scalebox{0.75}{1080} & \textbf{\scalebox{0.75}{1.086}} & \textbf{\scalebox{0.75}{0.749}} & \underline{\scalebox{0.75}{1.113}} & \underline{\scalebox{0.75}{0.767}} & \scalebox{0.75}{1.896} & \scalebox{0.75}{1.004} & \scalebox{0.75}{1.588} & \scalebox{0.75}{0.943} \\
        & \scalebox{0.75}{1440} & \textbf{\scalebox{0.75}{2.163}} & \textbf{\scalebox{0.75}{1.100}} & \underline{\scalebox{0.75}{2.294}} & \underline{\scalebox{0.75}{1.147}} & \scalebox{0.75}{2.659} & \scalebox{0.75}{1.213} & \scalebox{0.75}{2.658} & \scalebox{0.75}{1.237} \\
        & \scalebox{0.75}{1800} & \scalebox{0.75}{--} & \scalebox{0.75}{--} & \scalebox{0.75}{--} & \scalebox{0.75}{--} & \scalebox{0.75}{--} & \scalebox{0.75}{--} & \scalebox{0.75}{--} & \scalebox{0.75}{--} \\
        & \scalebox{0.75}{2160} & \scalebox{0.75}{--} & \scalebox{0.75}{--} & \scalebox{0.75}{--} & \scalebox{0.75}{--} & \scalebox{0.75}{--} & \scalebox{0.75}{--} & \scalebox{0.75}{--} & \scalebox{0.75}{--} \\
    \midrule

    \multirow{4}{*}{\scalebox{0.75}{Weather}} & \scalebox{0.75}{1080} & \underline{\scalebox{0.75}{0.356}} & \underline{\scalebox{0.75}{0.363}} & \textbf{\scalebox{0.75}{0.349}} & \textbf{\scalebox{0.75}{0.350}} & \scalebox{0.75}{0.379} & \scalebox{0.75}{0.376} & \scalebox{0.75}{0.371} & \scalebox{0.75}{0.371} \\
        & \scalebox{0.75}{1440} & \underline{\scalebox{0.75}{0.377}} & \underline{\scalebox{0.75}{0.375}} & \textbf{\scalebox{0.75}{0.375}} & \textbf{\scalebox{0.75}{0.366}} & \scalebox{0.75}{0.400} & \scalebox{0.75}{0.391} & \scalebox{0.75}{0.400} & \scalebox{0.75}{0.388} \\
        & \scalebox{0.75}{1800} & \textbf{\scalebox{0.75}{0.394}} & \underline{\scalebox{0.75}{0.386}} & \underline{\scalebox{0.75}{0.396}} & \textbf{\scalebox{0.75}{0.381}} & \scalebox{0.75}{0.416} & \scalebox{0.75}{0.402} & \scalebox{0.75}{0.423} & \scalebox{0.75}{0.405} \\
        & \scalebox{0.75}{2160} & \textbf{\scalebox{0.75}{0.406}} & \underline{\scalebox{0.75}{0.394}} & \underline{\scalebox{0.75}{0.412}} & \textbf{\scalebox{0.75}{0.392}} & \scalebox{0.75}{0.428} & \scalebox{0.75}{0.410} & \scalebox{0.75}{0.441} & \scalebox{0.75}{0.417} \\
    \midrule

    \multirow{4}{*}{\scalebox{0.75}{Solar}} & \scalebox{0.75}{1080} & \textbf{\scalebox{0.75}{0.253}} & \scalebox{0.75}{0.293} & \scalebox{0.75}{0.308} & \textbf{\scalebox{0.75}{0.286}} & \textbf{\scalebox{0.75}{0.253}} & \underline{\scalebox{0.75}{0.290}} & \underline{\scalebox{0.75}{0.259}} & \scalebox{0.75}{0.302} \\
        & \scalebox{0.75}{1440} & \underline{\scalebox{0.75}{0.273}} & \scalebox{0.75}{0.305} & \scalebox{0.75}{0.315} & \textbf{\scalebox{0.75}{0.293}} & \textbf{\scalebox{0.75}{0.259}} & \underline{\scalebox{0.75}{0.297}} & \scalebox{0.75}{0.288} & \scalebox{0.75}{0.314} \\
        & \scalebox{0.75}{1800} & \underline{\scalebox{0.75}{0.293}} & \scalebox{0.75}{0.316} & \scalebox{0.75}{0.323} & \textbf{\scalebox{0.75}{0.299}} & \textbf{\scalebox{0.75}{0.263}} & \underline{\scalebox{0.75}{0.302}} & \scalebox{0.75}{0.318} & \scalebox{0.75}{0.327} \\
        & \scalebox{0.75}{2160} & \underline{\scalebox{0.75}{0.317}} & \scalebox{0.75}{0.327} & \scalebox{0.75}{0.335} & \textbf{\scalebox{0.75}{0.306}} & \textbf{\scalebox{0.75}{0.274}} & \underline{\scalebox{0.75}{0.310}} & \scalebox{0.75}{0.352} & \scalebox{0.75}{0.340} \\
    \midrule

    \multirow{4}{*}{\scalebox{0.75}{Environment}} & \scalebox{0.75}{1080} & \underline{\scalebox{0.75}{0.240}} & \textbf{\scalebox{0.75}{0.359}} & \scalebox{0.75}{0.303} & \scalebox{0.75}{0.437} & \scalebox{0.75}{0.268} & \scalebox{0.75}{0.385} & \textbf{\scalebox{0.75}{0.238}} & \underline{\scalebox{0.75}{0.363}} \\
        & \scalebox{0.75}{1440} & \underline{\scalebox{0.75}{0.244}} & \textbf{\scalebox{0.75}{0.364}} & \scalebox{0.75}{0.315} & \scalebox{0.75}{0.451} & \scalebox{0.75}{0.269} & \scalebox{0.75}{0.387} & \textbf{\scalebox{0.75}{0.242}} & \underline{\scalebox{0.75}{0.370}} \\
        & \scalebox{0.75}{1800} & \textbf{\scalebox{0.75}{0.248}} & \textbf{\scalebox{0.75}{0.368}} & \scalebox{0.75}{0.320} & \scalebox{0.75}{0.457} & \underline{\scalebox{0.75}{0.267}} & \scalebox{0.75}{0.386} & \textbf{\scalebox{0.75}{0.248}} & \underline{\scalebox{0.75}{0.376}} \\
        & \scalebox{0.75}{2160} & \textbf{\scalebox{0.75}{0.252}} & \textbf{\scalebox{0.75}{0.371}} & \scalebox{0.75}{0.326} & \scalebox{0.75}{0.464} & \scalebox{0.75}{0.267} & \scalebox{0.75}{0.386} & \underline{\scalebox{0.75}{0.255}} & \underline{\scalebox{0.75}{0.384}} \\
    \midrule

    \multirow{4}{*}{\scalebox{0.75}{Wind}} & \scalebox{0.75}{1080} & \textbf{\scalebox{0.75}{1.350}} & \textbf{\scalebox{0.75}{0.867}} & \scalebox{0.75}{1.408} & \scalebox{0.75}{0.889} & \scalebox{0.75}{1.445} & \scalebox{0.75}{0.892} & \underline{\scalebox{0.75}{1.373}} & \underline{\scalebox{0.75}{0.870}} \\
        & \scalebox{0.75}{1440} & \textbf{\scalebox{0.75}{1.326}} & \textbf{\scalebox{0.75}{0.860}} & \scalebox{0.75}{1.384} & \scalebox{0.75}{0.885} & \scalebox{0.75}{1.384} & \scalebox{0.75}{0.876} & \underline{\scalebox{0.75}{1.340}} & \underline{\scalebox{0.75}{0.861}} \\
        & \scalebox{0.75}{1800} & \textbf{\scalebox{0.75}{1.296}} & \textbf{\scalebox{0.75}{0.853}} & \scalebox{0.75}{1.353} & \scalebox{0.75}{0.878} & \scalebox{0.75}{1.354} & \scalebox{0.75}{0.870} & \underline{\scalebox{0.75}{1.314}} & \underline{\scalebox{0.75}{0.856}} \\
        & \scalebox{0.75}{2160} & \textbf{\scalebox{0.75}{1.304}} & \textbf{\scalebox{0.75}{0.859}} & \scalebox{0.75}{1.357} & \scalebox{0.75}{0.884} & \scalebox{0.75}{1.366} & \scalebox{0.75}{0.879} & \underline{\scalebox{0.75}{1.320}} & \underline{\scalebox{0.75}{0.862}} \\
    \midrule

    \cellcolor{pink!40}\emph{\textbf{\scalebox{0.75}{Average}}} & \cellcolor{pink!40}\scalebox{0.75}{1080} & \cellcolor{pink!40}\textbf{\scalebox{0.75}{0.562}} & \cellcolor{pink!40}\textbf{\scalebox{0.75}{0.494}} & \cellcolor{pink!40}\underline{\scalebox{0.75}{0.595}} & \cellcolor{pink!40}\underline{\scalebox{0.75}{0.509}} & \cellcolor{pink!40}\scalebox{0.75}{0.702} & \cellcolor{pink!40}\scalebox{0.75}{0.551} & \cellcolor{pink!40}\scalebox{0.75}{0.638} & \cellcolor{pink!40}\scalebox{0.75}{0.528} \\
    \cellcolor{pink!40} & \cellcolor{pink!40}\scalebox{0.75}{1440} & \cellcolor{pink!40}\textbf{\scalebox{0.75}{0.696}} & \cellcolor{pink!40}\textbf{\scalebox{0.75}{0.543}} & \cellcolor{pink!40}\underline{\scalebox{0.75}{0.745}} & \cellcolor{pink!40}\underline{\scalebox{0.75}{0.565}} & \cellcolor{pink!40}\scalebox{0.75}{0.797} & \cellcolor{pink!40}\scalebox{0.75}{0.585} & \cellcolor{pink!40}\scalebox{0.75}{0.779} & \cellcolor{pink!40}\scalebox{0.75}{0.575} \\
    \cellcolor{pink!40} & \cellcolor{pink!40}\scalebox{0.75}{1800} & \cellcolor{pink!40}\textbf{\scalebox{0.75}{0.526}} & \cellcolor{pink!40}\textbf{\scalebox{0.75}{0.484}} & \cellcolor{pink!40}\underline{\scalebox{0.75}{0.564}} & \cellcolor{pink!40}\underline{\scalebox{0.75}{0.503}} & \cellcolor{pink!40}\scalebox{0.75}{0.593} & \cellcolor{pink!40}\scalebox{0.75}{0.522} & \cellcolor{pink!40}\scalebox{0.75}{0.569} & \cellcolor{pink!40}\scalebox{0.75}{0.507} \\
    \cellcolor{pink!40} & \cellcolor{pink!40}\scalebox{0.75}{2160} & \cellcolor{pink!40}\textbf{\scalebox{0.75}{0.544}} & \cellcolor{pink!40}\textbf{\scalebox{0.75}{0.495}} & \cellcolor{pink!40}\underline{\scalebox{0.75}{0.584}} & \cellcolor{pink!40}\underline{\scalebox{0.75}{0.516}} & \cellcolor{pink!40}\scalebox{0.75}{0.625} & \cellcolor{pink!40}\scalebox{0.75}{0.540} & \cellcolor{pink!40}\scalebox{0.75}{0.593} & \cellcolor{pink!40}\scalebox{0.75}{0.521} \\

    \bottomrule[1.5pt]
    \end{tabular}%
\end{table}

\section{Ablation Study}
\label{app:ablation_sensitivity}

\begin{table}[t]
  \caption{Controlled ablation definitions. Each variant changes only the
  listed training mechanism; architecture, optimizer, data split, and rolling
  evaluation are unchanged.}
  \label{tab:app_ablation_definitions}
  \centering
  \small
  \setlength{\tabcolsep}{4pt}
  \begin{tabular}{lccc}
    \toprule
    Model & Random block order & Teacher forcing & Free-running branch \\
    \midrule
    ROAR (full) & Yes & Yes & Dataset-specific \\
    Variant 1   & No  & Yes & Dataset-specific \\
    Variant 2   & Yes & No  & Weight 1.0 \\
    Variant 3   & Yes & Yes & Weight 0.0 \\
    \bottomrule
  \end{tabular}
\end{table}

\begin{table*}[t]
  \caption{Seven-dataset ablation summary corresponding to
  Table~\ref{tab:ablation_results}. Each cell is the three-seed mean MSE averaged
  over the four prediction horizons. $\Delta$ is the macro-average relative MSE
  change against the full model across the seven datasets; positive values
  indicate degradation.}
  \label{tab:app_ablation_multiseed}
  \centering
  \scriptsize
  \setlength{\tabcolsep}{3.4pt}
  \resizebox{\textwidth}{!}{%
  \begin{tabular}{lcccccccc}
    \toprule
    Model & ETTh1 & ETTh2 & ETTm1 & ETTm2 & Exchange & Environment & Wind & $\Delta$ \\
    \midrule
    ROAR (full) & $\mathbf{0.392}$ & $\mathbf{0.362}$ & $\mathbf{0.348}$ & $\mathbf{0.276}$ & $\mathbf{0.328}$ & $\mathbf{0.247}$ & $\mathbf{1.130}$ & 0.0\% \\
    Variant 1   & $0.398$ & $0.373$ & $0.351$ & $0.278$ & $0.458$ & $0.253$ & $1.140$ & +7.0\% \\
    Variant 2   & $0.424$ & $0.379$ & $0.357$ & $0.284$ & $0.402$ & $0.249$ & $1.131$ & +6.0\% \\
    Variant 3   & $0.402$ & $0.376$ & $0.502$ & $0.364$ & $\mathbf{0.328}$ & $0.250$ & $1.338$ & +14.6\% \\
    \bottomrule
  \end{tabular}%
  }
\end{table*}

\begin{figure*}[!htb]
  \centering
  \includegraphics[width=1.\textwidth]{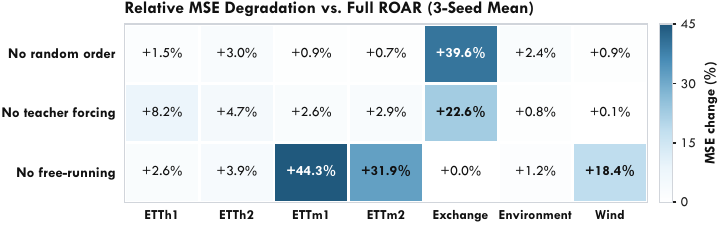}
  \Description{A heatmap shows the relative MSE change of three ROAR ablations
  against the full model on ETTh1, ETTh2, ETTm1, ETTm2, Exchange, Environment,
  and Wind. Positive values indicate worse performance.}
  \caption{Relative four-horizon average-MSE change of each ablation against
  full ROAR\@. Values are computed from the three-seed means in
  Table~\ref{tab:app_ablation_multiseed}; positive values denote degradation.}
  \label{fig:app_ablation_effects}
\end{figure*}

Tables~\ref{tab:app_ablation_definitions} and~\ref{tab:app_ablation_multiseed}
summarize the same seven-dataset, three-seed ablation comparison as
Table~\ref{tab:ablation_results} in the main text. Variant 1 replaces
independently sampled permutations with
fixed raster order. Variant 2 removes teacher forcing and uses only the
free-running branch. Variant 3 removes the free-running branch by setting its
weight to zero. Every comparison
keeps the dataset-specific tokenizer, predictor, optimizer, epoch budget, and
evaluation procedure fixed. Figure~\ref{fig:app_ablation_effects} visualizes the resulting relative MSE changes.

\paragraph{Random ordering.}
Removing random ordering increases macro-average relative MSE by 7.0\%. The
effect is concentrated on Exchange, where MSE rises by 39.6\%, followed by
ETTh2 at 3.0\%; the increases on the other five datasets range from 0.7\% to
2.4\%.

\paragraph{Teacher-forcing.}
Free-running-only training raises macro-average MSE by 6.0\%. The largest
degradation is on Exchange (22.6\%), followed by ETTh1 (8.2\%) and ETTh2
(4.7\%).
Teacher forcing supplies a stable one-step latent target, but its importance
depends on signal and configuration.

\paragraph{Free-running objective.}
Teacher-forcing-only training has the largest macro-average degradation,
14.6\%. It raises MSE by 44.3\% on ETTm1, 31.9\% on ETTm2, and 18.4\% on
Wind. Exchange is unchanged by construction because
its selected full configuration already has zero free-running weight.
Environment changes by only 1.2\%. These results support exposure to generated
latents for recursive robustness while also showing why the loss weight was
selected per dataset.

\FloatBarrier

\section{Additional Representation Visualizations}
\label{app:representation}

\begin{figure}[!htbp]
  \centering
  \includegraphics[width=\textwidth]{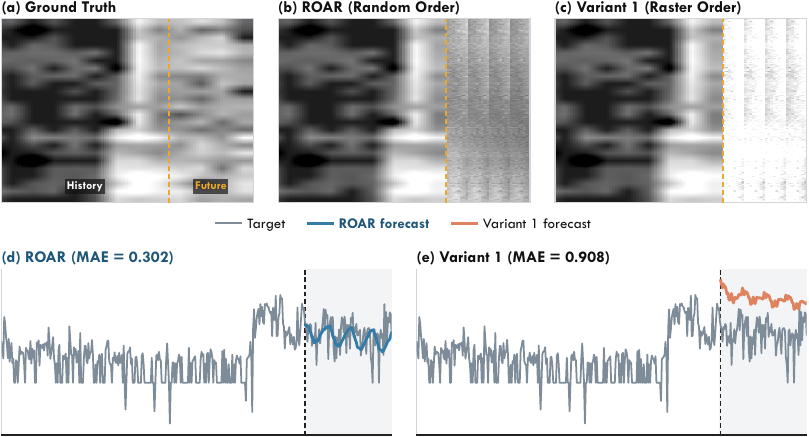}
  \caption{ROAR and Variant~1 on an ETTh2 test window (variable MULL). Images
  are cropped to the last eight days of history and the four future blocks
  (right of the dashed line). Variant~1 generates a nearly white future region,
  and its forecast is shifted far above the target.}
  \label{fig:app_repr_etth2}
\end{figure}

\begin{figure}[!htbp]
  \centering
  \includegraphics[width=\textwidth]{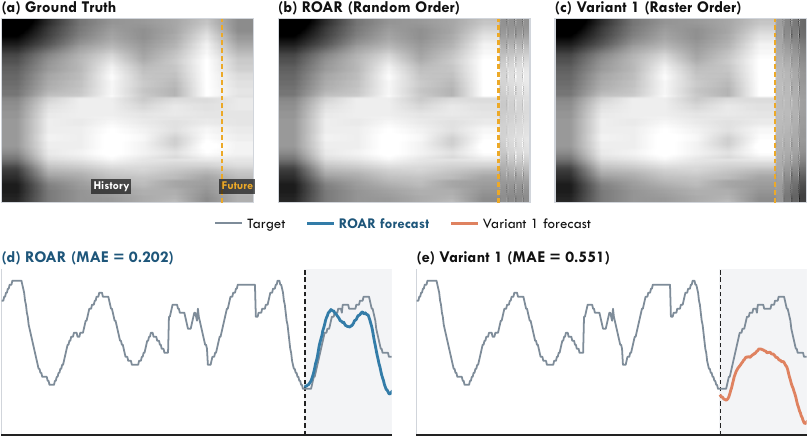}
  \caption{ROAR and Variant~1 on a Wind test window (fifth variable). Wind is
  folded with a period of 96 steps, so the full image is shown and the four
  future blocks occupy the narrow region to the right of the dashed line.
  Variant~1 draws a darker future region, and its forecast underestimates the
  level of the target.}
  \label{fig:app_repr_wind}
\end{figure}

\begin{figure}[!htb]
  \centering
  \includegraphics[width=\textwidth]{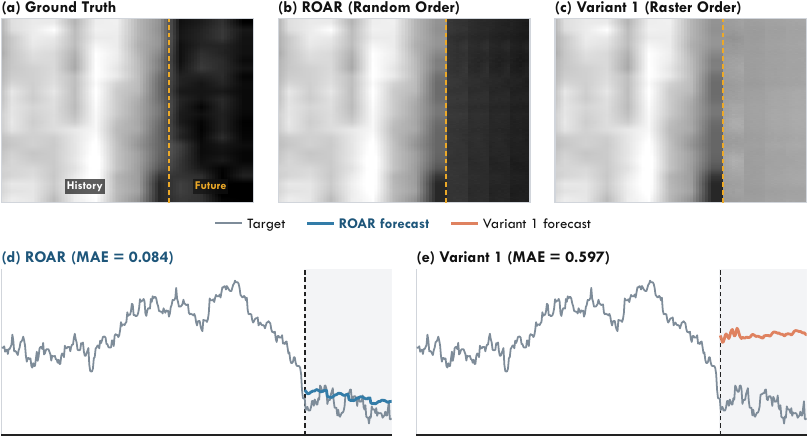}
  \caption{ROAR and Variant~1 on an Exchange test window. Images are cropped
  to the last eight days of history and the four future blocks (right of the
  dashed line). After the sharp drop at the end of the history, ROAR draws a
  dark future region that matches the ground truth, whereas Variant~1 draws a
  mid-grey region and forecasts a level well above the target.}
  \label{fig:app_repr_exchange}
\end{figure}

Figures~\ref{fig:app_repr_etth2}--\ref{fig:app_repr_exchange} extend
Figure~\ref{fig:repr} to three more datasets. Each figure uses the ROAR and
Variant~1 checkpoints of the same seed from the ablation study and shows a
single 96-step generation, i.e., the four future blocks of the image. As in the
main text, the history image is the same for both models, and the examples
illustrate individual windows rather than test-set averages.

\clearpage
\FloatBarrier

\section{Hyperparameter Selection and Result Audit}
\label{app:hyperparameter_search}

\paragraph{Search protocol.}
The search varied tokenizer width/depth, predictor width/depth, learning rate,
batch size, dropout, epoch budget, and curriculum parameters. A coarse
capacity search was followed by local optimization and, where enabled, a
curriculum search. Candidate checkpoints were selected by validation loss and
then evaluated with the common four-horizon rolling protocol. The ranking
criterion is average MSE across $H\in\{96,192,336,720\}$; no horizon-specific
checkpoint is selected.

\paragraph{Aggregation protocol.}
A result is eligible only when all requested horizon metrics are present and
finite. Interrupted jobs, smoke tests, and incomplete exports are excluded.
The aggregation script recomputes the four-horizon mean from horizon values.
Seed groups require an exact configuration match and differ only in seed;
neighboring hyperparameter candidates are retained as search evidence but are
not treated as repeated trials.

\paragraph{Audit trail.}
Every retained run records the dataset file, dimensions, split interface,
periodicity, context and target lengths, tokenizer checkpoints, predictor
architecture, optimizer settings, curriculum settings, seed, selected
checkpoint, and horizon-wise MSE/MAE\@. The downloaded audit set contains the
raw training/evaluation output, JSON configuration, per-horizon CSV files, and
summary exports. The ROAR-specific numerical tables in this appendix were
recomputed from those exports; the comparative Average columns reproduce
Table~\ref{tab:2}. The seven-dataset ablation table aggregates three seeds for
each of four variants.

\section{Reproducibility Checklist}
\label{app:reproducibility}

\begin{itemize}
  \item \textbf{Data:} dataset name, dimensionality, native frequency,
  chronological split, and folding periodicity are reported in
  Table~\ref{tab:app_dataset_settings}.
  \item \textbf{Model:} image size, six or seven history embeddings, four future
  latents, causal attention, order policy, normalization, frozen modules, and
  dataset-specific predictor sizes are specified above.
  \item \textbf{Optimization:} Adam learning rate, batch size, epoch budget,
  early-stopping patience, dropout, and the free-running warm-up are listed in
  Table~\ref{tab:app_configurations}; seed identities are reported in
  Section~\ref{app:seed_stability}.
  \item \textbf{Evaluation:} rollout chunk and context lengths, horizon set,
  target-free feedback, test-loader behavior, metric scale, scalar weighting,
  and averaging rule are explicitly defined.
  \item \textbf{Statistics:} horizon-level values, sample counts, and sample
  standard deviations are given in Table~\ref{tab:app_forecasting_results};
  the controlled ablation uses three seeds for every cell.
\end{itemize}

\section{Limitations}
\label{app:limitations}

ROAR shares parameters across variables but does not explicitly model
cross-variable interactions. Long horizons require recursive generation and
can accumulate error; Exchange at $H=720$ is the clearest example. The
periodicity and predictor capacity are selected per dataset, which increases
search cost and limits claims of a universal configuration. Deterministic
inference uses one fixed serialization and does not provide calibrated predictive
uncertainty. 
ROAR also trails the best baseline on Traffic, the benchmark with the most channels, where cross-variable modeling matters most.

The controlled component study covers seven datasets: five main-table datasets
and the supplementary ETTh1 and ETTh2 datasets. Weather, Solar, and Traffic are
not included. Exchange cannot identify a free-running effect because its
selected full setting already disables that branch. Future work should evaluate cross-channel token interaction,
probabilistic aggregation over valid orders, adaptive periodicity, irregular
sampling, and fixed-budget multi-seed comparisons on every benchmark.

% Added in the revision. All content in this file is shown in blue.
{\section{Random-Order Autoregression on 1D Temporal Tokens}
\label{app:control_1d}

To isolate the contribution of the visual representation, we compare standard
and random-order autoregression on 1D temporal tokens and 2D visual tokens.
For each dataset, the paired variants use the same forecasting predictor,
teacher-forcing and free-running objectives, loss schedules, optimizer, epoch
budget, early stopping, and evaluation protocol; only the
representation-specific tokenizer differs. Table~\ref{tab:app_control_1d}
shows that 2D visual tokens outperform 1D temporal tokens under both generation
orders, while random-order autoregression on 2D visual tokens performs best.

\begin{table}[!htb]
  \caption{Average MSE over $H\in\{96,192,336,720\}$ for standard and
  random-order autoregression on 1D temporal tokens and 2D visual tokens
  (mean $\pm$ sample standard deviation over three seeds).}
  \label{tab:app_control_1d}
  \centering
  \small
  \setlength{\tabcolsep}{5pt}
  \begin{tabular}{llccc}
    \toprule
    Tokens & Autoregression & ETTh1 & ETTm1 & Exchange \\
    \midrule
    1D temporal      & standard     & 0.4102 $\pm$ 0.0027 & 0.3651 $\pm$ 0.0134 & 0.6415 $\pm$ 0.1975 \\
    1D temporal      & random-order & 0.4086 $\pm$ 0.0015 & 0.3560 $\pm$ 0.0018 & 0.4691 $\pm$ 0.1867 \\
    2D visual        & standard     & 0.3982 $\pm$ 0.0027 & 0.3512 $\pm$ 0.0030 & 0.4584 $\pm$ 0.0644 \\
    2D visual (ROAR) & random-order & \textbf{0.3917 $\pm$ 0.0045} & \textbf{0.3476 $\pm$ 0.0016} & \textbf{0.3275 $\pm$ 0.0260} \\
    \bottomrule
  \end{tabular}
\end{table}

\section{Sensitivity to the Period}
\label{app:period_sensitivity}

Figure~\ref{fig:app_period} shows the sensitivity of ROAR to the period $P$, and
Table~\ref{tab:app_period} lists the plotted values. On benchmarks with a clear
and stable temporal structure, altering the dominant period changes the phase
alignment of the visual representation, which leads to a performance
degradation. A smaller period splits one complete cycle across several columns,
which weakens the ability of each column to express the full intra-period
pattern. A larger period packs several cycles into one column, which introduces
redundant information and leaves fewer repeated periods across columns.

\begin{figure}[!htb]
  \centering
  \includegraphics[width=\linewidth]{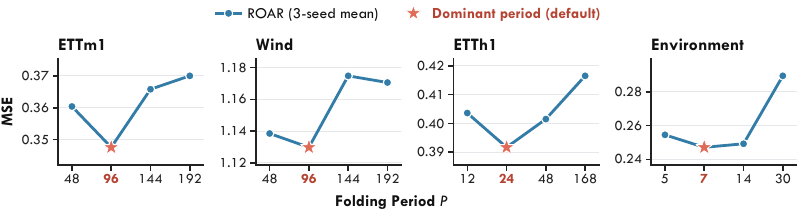}
  \caption{Average MSE over the four horizons under different periods $P$.
  The red star marks the dominant period.}
  \label{fig:app_period}
\end{figure}

\begin{table}[!htb]
  \caption{Average MSE over the four horizons under different periods $P$ (mean
  $\pm$ standard deviation over three seeds), as plotted in
  Figure~\ref{fig:app_period}. The change is relative to the dominant period,
  shown in bold.}
  \label{tab:app_period}
  \centering
  \small
  \begin{tabular}{llcr}
    \toprule
    Dataset & $P$ & Average MSE & Change \\
    \midrule
    \multirow{4}{*}{ETTm1}
     & 48           & 0.3604 $\pm$ 0.0048 & +3.7\% \\
     & \textbf{96}  & \textbf{0.3476} $\pm$ 0.0016 & -- \\
     & 144          & 0.3658 $\pm$ 0.0058 & +5.2\% \\
     & 192          & 0.3700 $\pm$ 0.0052 & +6.4\% \\
    \midrule
    \multirow{4}{*}{Wind}
     & 48           & 1.1385 $\pm$ 0.0081 & +0.8\% \\
     & \textbf{96}  & \textbf{1.1298} $\pm$ 0.0068 & -- \\
     & 144          & 1.1748 $\pm$ 0.0053 & +4.0\% \\
     & 192          & 1.1706 $\pm$ 0.0031 & +3.6\% \\
    \midrule
    \multirow{4}{*}{ETTh1}
     & 12           & 0.4036 $\pm$ 0.0129 & +3.0\% \\
     & \textbf{24}  & \textbf{0.3917} $\pm$ 0.0045 & -- \\
     & 48           & 0.4015 $\pm$ 0.0062 & +2.5\% \\
     & 168          & 0.4165 $\pm$ 0.0129 & +6.3\% \\
    \midrule
    \multirow{4}{*}{Environment}
     & 5            & 0.2545 $\pm$ 0.0008 & +3.0\% \\
     & \textbf{7}   & \textbf{0.2471} $\pm$ 0.0015 & -- \\
     & 14           & 0.2492 $\pm$ 0.0006 & +0.8\% \\
     & 30           & 0.2895 $\pm$ 0.0008 & +17.2\% \\
    \bottomrule
  \end{tabular}
\end{table}

\FloatBarrier
\section{Additional Comparisons with Language-Model-Based Forecasters}
\label{app:lm_forecasters}

We compare ROAR with SCALER and the Chronos family. For SCALER, we evaluate
the public implementation using its default model configuration, with the learning rate selected on the validation split. Table~\ref{tab:app_scaler} shows that ROAR obtains lower mean MSE and MAE on Exchange, Environment, and Wind.

\begin{table}[!htb]
  \caption{MSE and MAE at $H=96$ for ROAR and the SCALER public implementation
  (mean $\pm$ sample standard deviation over three seeds).}
  \label{tab:app_scaler}
  \centering
  \small
  \setlength{\tabcolsep}{4pt}
  \resizebox{\textwidth}{!}{%
  \begin{tabular}{lcccc}
    \toprule
    Dataset & ROAR MSE & ROAR MAE & SCALER MSE & SCALER MAE \\
    \midrule
    Exchange    & \textbf{0.0900 $\pm$ 0.0027} & \textbf{0.2148 $\pm$ 0.0023} & 0.1414 $\pm$ 0.0133 & 0.2895 $\pm$ 0.0143 \\
    Environment & \textbf{0.2578 $\pm$ 0.0017} & \textbf{0.3651 $\pm$ 0.0019} & 0.2687 $\pm$ 0.0063 & 0.3870 $\pm$ 0.0118 \\
    Wind        & \textbf{0.9017 $\pm$ 0.0056} & \textbf{0.6573 $\pm$ 0.0037} & 0.9153 $\pm$ 0.0081 & 0.6620 $\pm$ 0.0048 \\
    \bottomrule
  \end{tabular}%
  }
\end{table}

We evaluate Chronos-T5-base, Chronos-Bolt-base, and Chronos-2 zero-shot on
ETTm1 and ETTm2. Table~\ref{tab:app_chronos} shows that
ROAR obtains lower four-horizon average MSE than all three Chronos models on
both datasets, while Chronos-2 obtains the lowest average MAE.

\begin{table}[!htb]
  \caption{MSE / MAE for ROAR and three zero-shot Chronos models. ROAR values
  are three-seed means; Average is over the four horizons.}
  \label{tab:app_chronos}
  \centering
  \scriptsize
  \setlength{\tabcolsep}{3pt}
  \resizebox{\textwidth}{!}{%
  \begin{tabular}{llcccc}
    \toprule
    Dataset & $H$ & ROAR & Chronos-T5-base & Chronos-Bolt-base & Chronos-2 \\
    \midrule
    ETTm1 & 96      & 0.2886 / 0.3476 & 0.4476 / 0.4003 & 0.3272 / 0.3331 & 0.2969 / 0.3171 \\
          & 192     & 0.3286 / 0.3728 & 0.5532 / 0.4633 & 0.3822 / 0.3654 & 0.3584 / 0.3540 \\
          & 336     & 0.3593 / 0.3935 & 0.6312 / 0.5047 & 0.4275 / 0.3927 & 0.3991 / 0.3812 \\
          & 720     & 0.4139 / 0.4242 & 0.8362 / 0.5647 & 0.5167 / 0.4379 & 0.4799 / 0.4288 \\
          & Average & \textbf{0.3476} / 0.3845 & 0.6171 / 0.4832 & 0.4134 / 0.3822 & 0.3836 / \textbf{0.3703} \\
    \midrule
    ETTm2 & 96      & 0.1921 / 0.2805 & 0.1955 / 0.2722 & 0.1796 / 0.2460 & 0.1707 / 0.2363 \\
          & 192     & 0.2435 / 0.3129 & 0.2623 / 0.3179 & 0.2520 / 0.2942 & 0.2456 / 0.2880 \\
          & 336     & 0.2922 / 0.3436 & 0.3248 / 0.3592 & 0.3166 / 0.3364 & 0.3111 / 0.3328 \\
          & 720     & 0.3747 / 0.3941 & 0.4242 / 0.4202 & 0.4129 / 0.3956 & 0.3974 / 0.3893 \\
          & Average & \textbf{0.2756} / 0.3328 & 0.3017 / 0.3424 & 0.2903 / 0.3181 & 0.2812 / \textbf{0.3116} \\
    \bottomrule
  \end{tabular}%
  }
\end{table}

}

\end{document}